\pdfoutput=1

\documentclass[10pt,twocolumn,letterpaper]{article}

\usepackage[pagenumbers]{cvpr}      

\usepackage[stretch=30,shrink=30]{microtype}

\usepackage[T2A,OT1]{fontenc}
\usepackage[utf8]{inputenc}
\usepackage{CJKutf8}
\usepackage{listings}
\usepackage[breakable,skins]{tcolorbox}
\usepackage{tabularx,array}
\definecolor{cvprblue}{rgb}{0.21,0.49,0.74}
\usepackage[pagebackref,breaklinks,colorlinks,allcolors=cvprblue]{hyperref}

\def\confName{CVPR}
\def\confYear{2027}

\title{VideoPkg: Bringing Code-as-Action to Small Video Agents}

\author{\parbox{\dimexpr\textwidth-2\tabcolsep\relax}{\centering
\normalsize
Chengqi Duan$^{1,*}$\quad Zhekai Chen$^{1,*}$\quad Donglei Yu$^2$\quad Auden$^{2,\dagger}$\quad Yueman Feng$^1$\quad Zirun Guo$^3$\\
Weiyang Jin$^1$\quad Ruichuan An$^4$\quad Binxiao Xu$^4$\quad Steve Yves$^2$\quad Xihui Liu$^{1,\ddagger}$\\[3pt]
{\small $^1$University of Hong Kong\quad $^2$Tencent\quad $^3$Zhejiang University\quad $^4$Peking University}\\[2pt]
{\footnotesize $^*$Equal contribution\quad $^\dagger$Project lead\quad $^\ddagger$Corresponding author}
}}

\makeatletter
\patchcmd{\@maketitle}{\vskip .375in}{\vskip -4pt}{}{}
\patchcmd{\@maketitle}{\vspace*{24pt}}{\vspace*{8pt}}{}{}
\patchcmd{\@maketitle}{\vskip .5em}{\vskip 0pt}{}{}
\patchcmd{\@maketitle}{\vspace*{12pt}
   \end{center}}{\vspace*{0pt}
   \end{center}}{}{}
\makeatother

\begin{document}
\maketitle
\raggedbottom
\begin{abstract}
Code-as-Action enables video agents to gather evidence and perform computations through executable Python code. Small vision-language models offer faster inference and enable deployment on memory-constrained devices. However, small models often struggle to write reliable Python code for tasks such as extracting video clips and cropping frames, preventing them from obtaining the visual evidence needed for reasoning. We introduce VideoPkg to reduce the burden of writing code for video reasoning. It includes an importable Python package of video processing and perception helpers that agents can call while remaining free to write code beyond the provided functions. We develop the Code-as-Action Video Harness (CAVH) to connect isolated code execution with video and perception services, preserve task state, and return feedback and selected visual observations. Within CAVH, we collect teacher trajectories for video understanding and video deep research, filter them for answer correctness and evidence grounding, and train a 2B video agent through supervised fine-tuning followed by reinforcement learning. Our framework improves the performance of a large pretrained model without additional training, while SFT followed by RL enables a 2B model to outperform its base model on long-video understanding and video deep research. An ablation study over action spaces further shows that the small model learns code-based workflows more effectively with VideoPkg than with Python alone. We release our code, data, and model checkpoints at \url{https://github.com/HKU-MMLab/VideoPkg}.
\end{abstract}
\begin{figure}[!t]
  \centering
  \includegraphics[width=0.9\columnwidth]
    {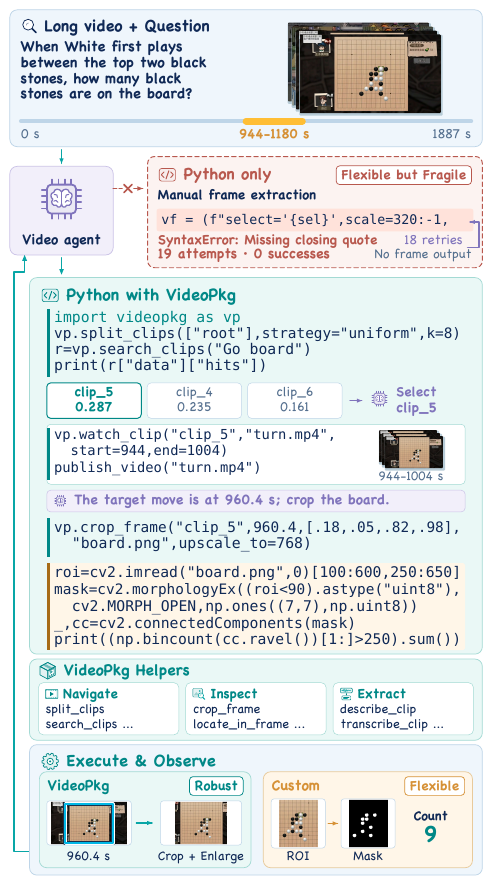}
  \vspace{-5pt}
  \caption{\textbf{VideoPkg brings Code-as-Action to small video agents.} Executable Python gives agents flexibility, but small models often make errors when writing code to extract clips or crop frames. VideoPkg simplifies these operations through provided helpers while preserving the ability to write additional Python code. The agent uses helpers to locate and crop a Go board, then counts black stones with custom Python code beyond these helpers.}
  \label{fig:teaser}
\end{figure}    
\section{Introduction}
\label{sec:intro}

Vision-language agents increasingly use tools to inspect visual details and retrieve evidence beyond a single forward pass~\cite{yang2023mm,wu2024v,qi2025cogcom,liu2025visual,zheng2026deepeyes,huang2025visualtoolagent,an2024mc,Chen2026UniClawBenchAU,Chen2026MACROAM}. Expressing these actions as executable code allows agents to compose tools, pass intermediate results between operations, and implement computations beyond predefined functions~\cite{wang2024executable,suris2023vipergpt}. For video tasks, these capabilities support iterative exploration of evidence across frames and clips. Each exploration step requires model inference. Small VLMs reduce inference time and memory use, allowing deployment on resource-constrained devices that cannot accommodate large models.

However, generating executable code requires models to manage multi-step workflows and recover from execution errors. Existing video agents that support flexible code execution typically rely on strong pretrained models without additional training \cite{cho2026spatialclaw,rauf2026hpp,menon2025caviar,zheng2026pearl, feng2026m2amultimodalmemoryagent}, while trainable approaches often impose stricter action constraints. VideoPro \cite{li2026videopro} disallows imports, whereas VideoThinker \cite{li2026videothinker} expresses actions as structured tool calls rather than executable Python. Code-X \cite{chen2026sandboxed} trains 9B and 27B multimodal coding agents, but enabling substantially smaller models to learn flexible code-based actions remains largely unexplored.

Even basic video operations can require multi-step Python code, from decoding videos and extracting clips to managing files. For small models, implementing these operations from scratch can lead to execution errors that require code correction before they can gather the visual evidence needed to answer the question. We introduce \textbf{VideoPkg} to reduce the coding burden of Code-as-Action for small video agents. It includes a Python package of video processing and perception helpers that simplify routine operations (Figure~\ref{fig:teaser}). Agents can call these helpers within Python and write additional code for computations that the helpers do not provide.

Building small video agents with VideoPkg presents three key challenges. First, we must identify a compact yet effective set of helpers for video processing and perception without limiting programming flexibility. Second, the execution harness must isolate model-generated code while giving these helpers access to video assets and perception services, and preserve task state across actions. Third, the lack of training trajectories for this action space requires us to construct demonstrations that provide meaningful learning signals rather than merely yield correct answers.

To address these challenges, we organize video processing and perception into composable helpers for navigating clips, inspecting visual details, and extracting information. We implement a Code-as-Action Video Harness (CAVH), which connects sandboxed Python execution to host-side video and perception services, preserves task state across actions, and returns execution feedback and selected visual observations. Within this harness, we collect trajectories from a stronger teacher model, retain those with correct answers supported by evidence gathered during the interaction, and use them for supervised fine-tuning of a 2B VLM, followed by reinforcement learning. Experiments on LVBench~\cite{wang2025lvbench}, LongVideoBench~\cite{wu2024longvideobench}, VideoDR-Bench~\cite{fang2026video}, and VideoDR~\cite{liu2026watching} demonstrate improvements over the base model. Comparisons with Python-only execution and structured tool calling further support the value of combining video helpers with flexible programming for small-model learning. We also analyze learning from failed interactions, tool-use patterns across SFT and RL, and programming beyond predefined helpers.

Our main contributions are summarized as follows:
\begin{itemize}
\item We introduce \textbf{VideoPkg} to make Code-as-Action easier for small video agents to learn, with a Python helper package to reduce coding effort and CAVH for training and evaluation.
\item We train a 2B Code-as-Action agent through trajectory distillation followed by reinforcement learning. Controlled action-space comparisons support combining reusable video helpers with flexible programming over Python-only execution and structured tool calling.
\item We provide an empirical analysis of code-based video agents, examining learning from failed interactions, tool-use patterns across SFT and RL, and programming behaviors beyond predefined helpers.
\end{itemize}

\section{Related Work}

\subsection{Agentic Video Reasoning}
Video agents address sparse evidence in long videos by iteratively deciding what to inspect. VideoAgent~\cite{wang2024videoagent} retrieves relevant frames through an LLM-guided loop, while VideoAgent2~\cite{zhi2025videoagent2} adapts evidence collection using uncertainty estimates. VideoSeek~\cite{lin2026videoseek} and LensWalk~\cite{li2026lenswalk} enable query-driven exploration at multiple temporal granularities. VideoExplorer~\cite{yuan2025videoexplorer} learns structured video reasoning from demonstration trajectories, while SAGE~\cite{jain2026sage} trains adaptive evidence acquisition policies through reinforcement learning. Beyond evidence contained in the video, VideoDR~\cite{liu2026watching} evaluates reasoning over visual cues and open-web evidence; VideoSearcher~\cite{gao2026videosearcher} learns to coordinate temporal localization, spatial inspection, and multimodal search. These works establish adaptive evidence acquisition as a shared mechanism for long-video understanding and video deep research.

\subsection{Code-as-Action for Video Agents}
Program-based agents compose tools and computations~\cite{wang2024executable,gupta2023visual,suris2023vipergpt}. Visual Sketchpad~\cite{hu2024visual} and CodePlot-CoT~\cite{duan2026codeplot} use generated images as intermediate reasoning steps. SpatialClaw~\cite{cho2026spatialclaw} and HPP~\cite{rauf2026hpp} support iterative Python execution with persistent state, but rely on pretrained coding capabilities without training a dedicated video-agent policy. CAViAR~\cite{menon2025caviar} similarly combines code execution with critic-based trajectory selection. Among trainable approaches, VideoPro~\cite{li2026videopro} generates and refines Python programs within a restricted execution environment that disallows imports, while VideoThinker~\cite{li2026videothinker} learns to invoke a fixed set of video tools. Code-X~\cite{chen2026sandboxed} trains multimodal coding agents to process video and other modalities through general-purpose terminal commands and self-authored scripts. Our focus is on learning Code-as-Action with small VLMs, examining how video helpers affect trajectory learning compared with both Python-only execution and structured tool calling.

\section{Package-Based Code-as-Action}

\begin{figure*}[t]
  \centering
  \includegraphics[width=0.97\textwidth]
    {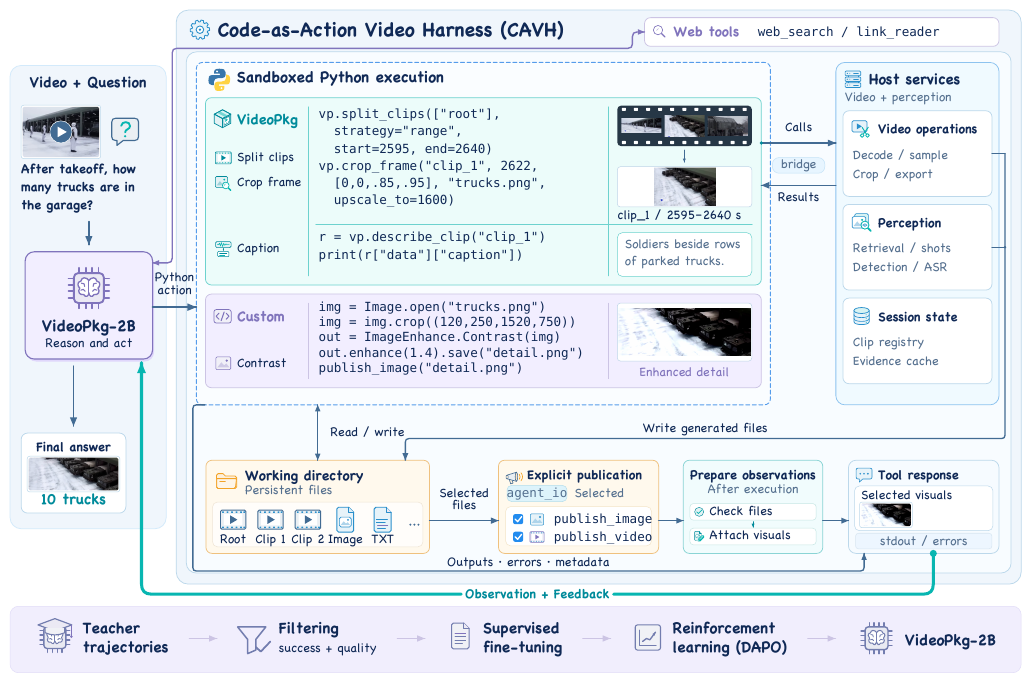}
  \caption{\textbf{Overview of VideoPkg and CAVH.} Agents call VideoPkg helpers and perform additional computations in Python. CAVH connects sandboxed execution to host-side video and perception services, returning feedback and selected visual observations. Files and session state persist across actions. Web Search and Link Reader are separate tools. We train VideoPkg-2B through SFT on filtered teacher trajectories, followed by RL.}
  \label{fig:method}
\end{figure*}

\subsection{Code-as-Action for Small VLMs}
Code-as-Action offers video agents the flexibility to compose tools and perform computations beyond predefined functions. However, exploiting this flexibility requires models to implement video operations that involve decoding, file management, and intermediate result handling. Small VLMs reduce per-step inference time and memory use, enabling deployment on devices that cannot accommodate large models. Small models can also struggle to identify key information among many video frames, making it important to narrow the search to relevant clips and inspect selected regions closely. Yet implementing these operations reliably is difficult for small models, and faulty code must be corrected before they can obtain the intended evidence. We therefore seek to reduce the complexity of the code they need to generate while preserving their programming flexibility. VideoPkg provides reusable helpers for common video operations that models can call within their Python code, while remaining free to implement additional functionality. Figure~\ref{fig:method} gives an overview of VideoPkg and CAVH. The following sections describe the helpers and how CAVH supports their execution in multi-step trajectories.

\subsection{Video Helpers for Code-as-Action}
\label{sec:package}
To simplify video handling, the Python package uses clips, each representing a temporal interval in the source video. A clip has a unique identifier and retains its position on the original timeline, allowing different helpers to refer to the same segment without creating and tracking separate video files. The full video is initially represented by a root clip, from which the agent can define smaller segments as needed. Times are measured in global video seconds by default, with an option to specify times relative to a clip. This shared representation provides a consistent way to navigate the video, inspect visual details, and extract information. We implement these operations as ten helpers in the Python package \texttt{videopkg}.

\paragraph{Clip navigation.}
To find relevant evidence in a long video, the agent needs to organize its timeline and choose which segments to inspect. \texttt{list\_clips} lists the available clips, their time ranges, and whether descriptions or transcripts have already been obtained. \texttt{split\_clips} creates subclips from specified intervals, uniform partitions, or shot boundaries detected by TransNetV2~\cite{soucek2024transnet}. Splitting only records new intervals; video files are produced when requested for observation. Once candidate clips are defined, \texttt{search\_clips} ranks them by relevance to a text query using LanguageBind visual embeddings~\cite{zhu2024languagebind}, existing descriptions, or transcripts. Together, these helpers let the agent select temporal regions for further examination.

\paragraph{Visual inspection.}
Relevant evidence may span a sequence of actions or occupy only a small region of a frame. We therefore provide helpers for inspecting the video at different temporal and spatial scales. \texttt{build\_overview} arranges sampled frames into a grid with timestamps for a quick view of a segment, while \texttt{watch\_clip} exports a selected interval as a video for observing actions and changes over time. To examine spatial details, \texttt{locate\_in\_frame} returns normalized bounding boxes for a queried target, and \texttt{crop\_frame} crops and enlarges a chosen region from the original frame. The returned boxes can be passed directly to the cropping helper, allowing the agent to move from object localization to closer inspection.

\paragraph{Information extraction.}
Some questions require evidence that is easier to use in textual form, such as spoken words, visible text, or a description of an event. \texttt{describe\_clip} generates a visual description of a segment, \texttt{transcribe\_clip} returns speech transcripts with global timestamps, and \texttt{inspect\_frame} answers a question about a single frame. Descriptions and transcripts are stored with their clips so that the agent can reuse or search them in later actions. Visual description and frame question answering use the same VLM as the acting agent, while speech transcription uses Whisper~\cite{radford2023robust} and object localization uses Grounding DINO~\cite{liu2024grounding}.

\paragraph{Tool composition and observation selection.}
The helpers return structured data and paths to generated files, allowing the agent to use their results in subsequent computations within a Python action. The agent also decides which generated images and videos to view by calling \texttt{publish\_image} or \texttt{publish\_video} from \texttt{agent\_io}. Intermediate files can thus be used for computation without adding every artifact to the model context. In CAVH, questions requiring evidence beyond the video can additionally be addressed using \texttt{web\_search} and \texttt{link\_reader}, provided as separate tools alongside Python execution.

\subsection{Code-as-Action Video Harness}
\label{sec:harness}
To support multi-step reasoning with the helper package, we build CAVH for training and evaluation. The harness executes model-generated code, connects helper calls to host-side services, and returns feedback and selected observations.

Model-generated Python code runs in an isolated sandbox with standard Python libraries and read-only access to the source video. The sandbox has no network access or GPU and operates with a read-only root filesystem and resource limits. Through \texttt{videopkg}, the code can request host-side video operations, such as decoding frames and exporting clips, as well as model-based perception, including object detection, speech transcription, and visual question answering. Perception models run on host GPUs, allowing sandboxed code to use these capabilities without direct GPU access. Each helper call passes through an authenticated bridge that permits only registered functions. The host validates the arguments, performs the requested operation, and returns structured results, writing any generated images or videos to the sandbox working directory.

Each Python action starts a fresh process, while files and host-side session state persist throughout a task. The VideoPkg session maintains the clip registry and cached descriptions, transcripts, and visual embeddings, allowing later actions to reuse earlier results without preserving Python variables. The harness returns execution output and artifact metadata, and reports helper failures with error messages and correction suggestions. Python exceptions, timeouts, and rejected publication requests are also included in the tool response.

Generated files do not automatically become visual observations. The agent selects which images and videos to inspect through \texttt{publish\_image} and \texttt{publish\_video} from \texttt{agent\_io}. After execution, the host validates the selected files and attaches their visual content to the tool response. This mechanism supports both helper outputs and artifacts created by custom Python code, including files saved in earlier actions, while leaving unselected intermediate files outside the model context.

We keep web access outside the network-isolated sandbox and provide \texttt{web\_search} and \texttt{link\_reader} as top-level tools alongside \texttt{python}. We implement \texttt{web\_search} through Serper, supporting Google text, image, and reverse image search, and use Jina Reader for \texttt{link\_reader} to retrieve cleaned web-page text without summarization. Reverse image search accepts an image saved in the sandbox or a global video timestamp, enabling the agent to use a cropped visual clue or a source frame to retrieve external evidence.

\section{Experiments}
\label{sec:experiments}

\begin{table*}[t]
\centering
\caption{Long-video understanding and video deep research results. None denotes inference without tools. CAVH + VideoPkg enables the package, while CAVH (Web Tools Only) provides only web search and link reader. VideoPkg-2B starts from Qwen3-VL-2B-Instruct~\cite{bai2025qwen3}, with results after SFT and subsequent RL. All settings use a 256K sequence limit and sample videos at 2 fps, up to 2,048 frames. Input Visual Budget covers the initial video only, excluding later tool observations. Thinking indicates explicit reasoning ($\checkmark$: on; $\times$: off). Bold marks the best result in each block.}
\label{tab:main_results}
\begingroup
\small
\setlength{\tabcolsep}{4pt}
\renewcommand{\arraystretch}{1.1}
\resizebox{\textwidth}{!}{%
\begin{tabular}{@{}lclccccc@{}}
\hline\noalign{\vskip 1pt}\hline
\textbf{Model Name} & \textbf{Thinking} & \textbf{Harness} & \textbf{Input Visual Budget} & \textbf{LongVideoBench}~\cite{wu2024longvideobench} & \textbf{LVBench}~\cite{wang2025lvbench} & \textbf{VideoDR-Bench}~\cite{fang2026video} & \textbf{VideoDR}~\cite{liu2026watching} \\
\hline
\multicolumn{8}{l}{\textit{Harness Evaluation}} \\
\hline
Qwen3.8-27B~\cite{Qwen-3.8-27B} & $\times$ & None & \textit{224K} & 73.9 & 63.1 & 8.5 & 24.8 \\
& $\times$ & CAVH + VideoPkg & \textit{32K} & 76.2 & 64.8 & 26.0 & 56.6 \\
 & $\checkmark$ & None & \textit{224K} & 79.4 & 72.4 & 14.5 & 31.4 \\
 & $\checkmark$ & CAVH + VideoPkg & \textit{32K} & \textbf{82.0} & \textbf{74.8} & \textbf{29.5} & \textbf{66.2} \\
\hline
\multicolumn{8}{l}{\textit{Training Evaluation}} \\
\hline
Qwen3-VL-2B-Instruct~\cite{bai2025qwen3} & $\times$ & None & \textit{32K} & 48.4 & 43.7 & 3.0 & 4.8 \\
 & $\times$ & None & \textit{224K} & 48.6 & 47.4 & 4.5 & 8.0 \\
 & $\times$ & CAVH (Web Tools Only) & \textit{32K} & --- & --- & 9.5 & 14.2 \\
\cline{1-8}
VideoPkg-2B (SFT) & $\times$ & CAVH + VideoPkg & \textit{32K} & 53.7 & 48.4 & 12.5 & 16.0 \\
\textbf{VideoPkg-2B (SFT + RL)} & $\times$ & CAVH + VideoPkg & \textit{32K} & \textbf{56.6} & \textbf{50.7} & \textbf{16.0} & \textbf{21.4} \\
\hline\noalign{\vskip 1pt}\hline
\end{tabular}%
}

\endgroup
\end{table*}

\raggedbottom
\subsection{Trajectory Construction}
\label{sec:trajectory_construction}
We prepare question--answer pairs for video understanding and video deep research. We use CG-Bench~\cite{chen2025cg} for video understanding. For video deep research, we sample videos from a pool collected from YouTube, TikTok, Douyin, and Bilibili. We ensure that the training videos do not overlap with the evaluation videos in VideoDR or VideoDR-Bench. We identify an entity in each video and confirm its identity using web sources. Starting from this entity, we build a multi-hop evidence chain by searching for information about each preceding answer and recording evidence from the retrieved pages to support each step. We turn the chain into a question that describes the initial entity using visual clues without revealing its name. We check that the evidence supports every step, the chain is consistent, and the answer is uniquely determined. Finally, we filter out questions that models can answer without either video evidence or web retrieval.

\begin{figure}[t]
  \centering
  \includegraphics[width=0.90\columnwidth]
    {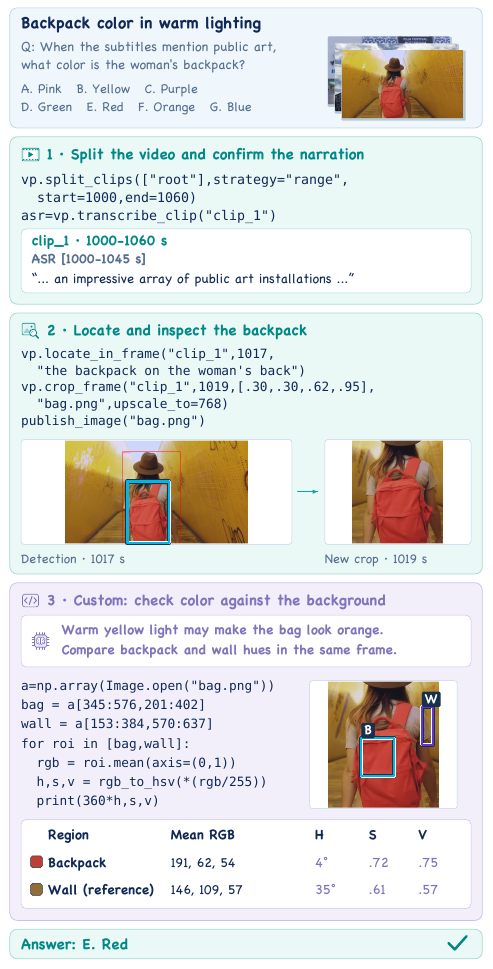}
  \caption{\textbf{A video reasoning trajectory with VideoPkg.} The agent transcribes speech to find the relevant interval, then locates and crops the backpack. Python code beyond the helpers compares its RGB and HSV values with the nearby wall, distinguishing red from orange under warm lighting and supporting the answer, red.}
  \label{fig:trajectory}
\end{figure}

We use Qwen3.8-27B~\cite{Qwen-3.8-27B} to generate teacher trajectories for both task types. For video understanding, the teacher answers each question with access to Python and VideoPkg (Figure~\ref{fig:trajectory}). For video deep research, we guide the teacher to first locate visual evidence with Python and VideoPkg, then search for related information using Web Search and Link Reader. This encourages searches based on observed evidence rather than guessed identities, while allowing further visual inspection during web retrieval. The prompts for both tasks are provided in the supplementary material. We retain trajectories with correct final answers and use Qwen3.8-27B for evidence-grounding checks: the judge assesses whether the final answer follows from the evidence collected earlier in the trajectory, rather than from unsupported guesses or prior knowledge alone. For model-caused tool failures, we mask the loss on the failed call while retaining the call and its feedback in the context. This preserves supervision on how to recover from errors while excluding the failed calls themselves from the training loss. We analyze this choice in detail in Section~\ref{sec:failed_interactions}. The final dataset contains 7,331 examples: 4,939 CG-Bench trajectories, 1,892 deep research trajectories, and 500 image QA examples from the 27B teacher. The image QA examples train the student to answer \texttt{inspect\_frame} requests.

\subsection{Training Setup}
\label{sec:training}
We fine-tune Qwen3-VL-2B-Instruct~\cite{bai2025qwen3} on the constructed trajectories. We update all language-model parameters while freezing the visual encoder and visual merger modules. Training is configured for three epochs on 32 H20 GPUs with a global batch size of 128. We use AdamW with a peak learning rate of $3\times10^{-5}$, $\beta_1=0.9$, $\beta_2=0.95$, weight decay of 0.01, and gradient clipping at 1.0. The learning rate follows a cosine schedule with 10\% warmup. The maximum length of a complete training sequence is 80K tokens. Videos are sampled at 2 fps with at most 2,048 frames and a visual budget of 32K tokens per video. After SFT, we continue training with DAPO~\cite{yu2026dapo} for 200 steps, using the remaining CG-Bench questions and our constructed web-search data. Each rollout allows up to 20 interaction rounds. We use AdamW with a constant learning rate of $2\times10^{-6}$, $\beta=(0.9, 0.999)$, and weight decay of 0.01. The batch size is 16. We sample 8 candidate trajectories per question with temperature 1.0 and top-$p$ 1.0. For trajectories with correct final answers, we give a penalty of 0.02 for each invalid tool-call (maximum 0.1).

\subsection{Evaluation and Main Results}
\label{sec:main_results}
We evaluate video understanding on LongVideoBench~\cite{wu2024longvideobench} and LVBench~\cite{wang2025lvbench}, and video deep research on VideoDR-Bench~\cite{fang2026video} and VideoDR~\cite{liu2026watching}. For LongVideoBench, we use the official setting with subtitles. Multiple-choice questions are scored by accuracy. For open-ended questions, we use Qwen3.8-max~\cite{Qwen-3.8-max} to judge whether the predicted answer is semantically consistent with the reference answer. All configurations use a maximum context length of 256K tokens, with input videos sampled at 2 fps up to 2,048 frames. Table~\ref{tab:main_results} reports the initial video token budget for each configuration. Agent configurations are based on CAVH and can interact for up to 20 rounds. A round may contain multiple tool calls. If the agent has not finished after round 19, we append a user message asking it to give its final answer in round 20 based on the evidence collected.

Table~\ref{tab:main_results} shows that CAVH with VideoPkg improves Qwen3.8-27B in both thinking modes without additional training, particularly on video deep research. These gains use a smaller initial video budget, with later tool observations adding to the context. SFT enables the 2B model to use CAVH with VideoPkg effectively, improving accuracy over the base model on all four benchmarks. Subsequent RL further improves performance across all four benchmarks. The trained agent also outperforms the Web Tools Only baseline on both deep research benchmarks. This is because python with VideoPkg helps locating key visual clues to guide more targeted web searches.

\begin{figure*}[!t]
\centering
\includegraphics[width=\textwidth]{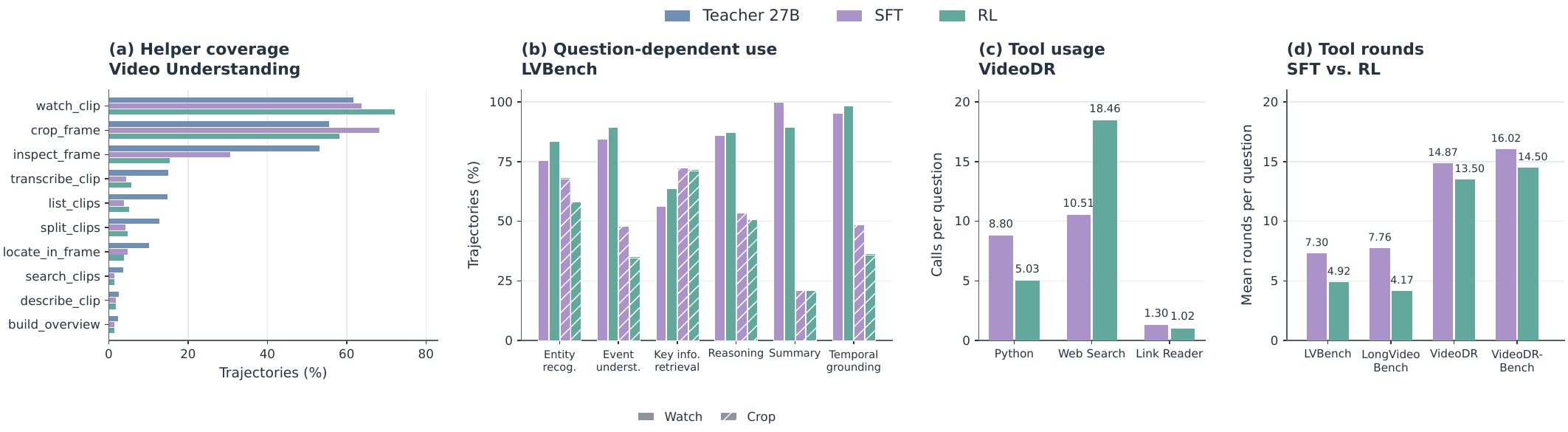}
\caption{\textbf{Tool-use patterns across training stages.} (a) Helper coverage for the 27B teacher and the SFT and RL students on video understanding. (b) Coverage of clip viewing and cropping by question type on LVBench. (c) Mean calls per question on VideoDR. (d) Mean interaction rounds across four benchmarks. One round can contain multiple tool calls.}
\label{fig:tool_patterns}
\end{figure*}

\subsection{Comparison of Action Spaces}
\label{sec:ablations}

We compare three action spaces within CAVH (Table~\ref{tab:helper_ablation}). Tool Calling invokes predefined video operations through structured calls. Python-only implements frame extraction, cropping, timestamp conversion, and result processing in code, accessing host-GPU perception models through lightweight Unix-socket interfaces. Python with VideoPkg exposes the same operations as Tool Calling as Python helpers, alongside custom code. Both Python settings share the sandbox configuration and underlying perception models.

We evaluate Qwen3.8-27B without additional training in both thinking modes, and Qwen3-VL-2B-Instruct before and after SFT and RL, across all three action spaces. For each action space, Qwen3.8-27B generates trajectories for the same 2,000 CG-Bench questions. We train the 2B model using training settings in Section~\ref{sec:training}. Each model is evaluated with its corresponding action space.

For the large model, both Python settings outperform Tool Calling on both benchmarks. Python supports both computations beyond predefined tools and loops or conditional branches that organize tool calls based on their results. VideoPkg improves 27B performance on LVBench and in non-thinking mode on LongVideoBench, with larger gains over Python-only for the trained 2B model. For the small model, performance is limited across all three action spaces before training. After SFT and RL, Python with VideoPkg achieves the highest accuracy, while Python-only shows the smallest gains. 2B model struggles to write python code. Frequent file and variable errors highlight the difficulty of managing complete video-processing workflows, which VideoPkg simplifies through reusable helpers. Tool Calling restricts actions to predefined operations. Across all four benchmarks, 5.73\% of our final 2B agent's trajectories contain computations beyond the helpers, and 27.26\% use loops or content-dependent control flow. Custom computation turns observations into evidence tailored to the question, while control flow lets agents systematically gather and combine evidence based on intermediate results. Section~\ref{sec:beyond_helpers} provides examples of computations beyond the helpers.

\section{Understanding Small Video Agents}
\label{sec:findings}

We now examine how SFT and RL shape agent behavior through analyses of failed interactions, tool-use patterns, and Python computations beyond the provided helpers.

\subsection{Learning from Failed Interactions}
\label{sec:failed_interactions}
Our training retains failed calls and their tool feedback in the context but masks the loss on the failed calls, following the partial-masking principle~\cite{chen2025training}. To evaluate this choice, we fine-tune Qwen3-VL-2B-Instruct on the same 2,000 teacher trajectories under three treatments: leaving them unchanged (Default), deleting failed interactions, and masking the loss on failed calls (Table~\ref{tab:failure_ablation}). All three variants use SFT only, with identical training and evaluation settings except for the treatment of failed interactions. Deleting failed calls and their responses reduces tool errors but sharply lowers answer accuracy. Retaining these interactions with loss masking achieves the lowest error rate while preserving accuracy, supporting our choice to keep failure context without supervising erroneous actions.

One possible explanation is that error feedback helps the model learn when and how to correct an action. For example, a missing-clip error followed by clip creation demonstrates a condition for valid tool use. Deleting the failed interaction removes this context from the subsequent correction. Masking preserves that connection while excluding the erroneous call from the training loss.

\begin{table}[t]
\centering
\caption{Action-space comparison on LongVideoBench~\cite{wu2024longvideobench} and LVBench~\cite{wang2025lvbench} using CAVH. The 27B model is evaluated in both thinking modes without additional training. Each 2B variant uses the same 2,000 questions for error-masked SFT, followed by 200 DAPO steps. Bold marks the best accuracy within each group.}
\label{tab:helper_ablation}
\begingroup
\small
\setlength{\tabcolsep}{0.6pt}
\renewcommand{\arraystretch}{1.05}
\begin{tabular}{@{}lcccc@{}}
\hline\noalign{\vskip 1pt}\hline
\textbf{Action space} & \textbf{Thinking} & \textbf{Train} & \textbf{LongVideoBench} & \textbf{LVBench} \\
\hline
\multicolumn{5}{l}{\textit{Qwen3.8-27B}~\cite{Qwen-3.8-27B}} \\
Tool Calling & $\times$ & $\times$ & 73.7 & 62.8 \\
Python & $\times$ & $\times$ & 74.2 & 64.6 \\
Python w/ VideoPkg & $\times$ & $\times$ & \textbf{76.2} & \textbf{64.8} \\
\cline{1-5}
Tool Calling & $\checkmark$ & $\times$ & 81.4 & 70.8 \\
Python & $\checkmark$ & $\times$ & \textbf{82.6} & 72.6 \\
Python w/ VideoPkg & $\checkmark$ & $\times$ & 82.0 & \textbf{74.8} \\
\hline
\multicolumn{5}{l}{\textit{Qwen3-VL-2B-Instruct}~\cite{bai2025qwen3}} \\
Tool Calling & $\times$ & $\times$ & 31.5 & 20.6 \\
Python & $\times$ & $\times$ & 34.2 & 24.6 \\
Python w/ VideoPkg & $\times$ & $\times$ & \textbf{34.4} & \textbf{25.8} \\
\cline{1-5}
Tool Calling & $\times$ & $\checkmark$ & 47.3 & 40.9 \\
Python & $\times$ & $\checkmark$ & 44.8 & 34.6 \\
\textbf{Python w/ VideoPkg} & $\times$ & $\checkmark$ & \textbf{51.1} & \textbf{47.1} \\
\hline\noalign{\vskip 1pt}\hline
\end{tabular}
\endgroup
\end{table}

\begin{table}[t]
\centering
\caption{Effects of failed-interaction handling on LVBench~\cite{wang2025lvbench}. Context indicates whether failed calls and tool feedback remain in the training sequence. Loss indicates supervision on failed calls. Error is the proportion of model-caused errors among all tool calls.}
\label{tab:failure_ablation}
\begingroup
\small
\setlength{\tabcolsep}{3.5pt}
\renewcommand{\arraystretch}{1.18}
\begin{tabular}{@{}lcccc@{}}
\hline\noalign{\vskip 1pt}\hline
\textbf{Setting} & \textbf{Context} & \textbf{Loss} & \textbf{Acc.} & \textbf{Error} \\
 & & & \textbf{(\%) $\uparrow$} & \textbf{(\%) $\downarrow$} \\
\hline
Default & $\checkmark$ & $\checkmark$ & 44.1 & 9.2 \\
Delete failures & $\times$ & $\times$ & 34.2 & 7.9 \\
Mask failed calls & $\checkmark$ & $\times$ & \textbf{45.3} & \textbf{3.11} \\
\hline\noalign{\vskip 1pt}\hline
\end{tabular}
\endgroup
\end{table}

\begin{figure*}[t]
\centering
\includegraphics[width=\textwidth]{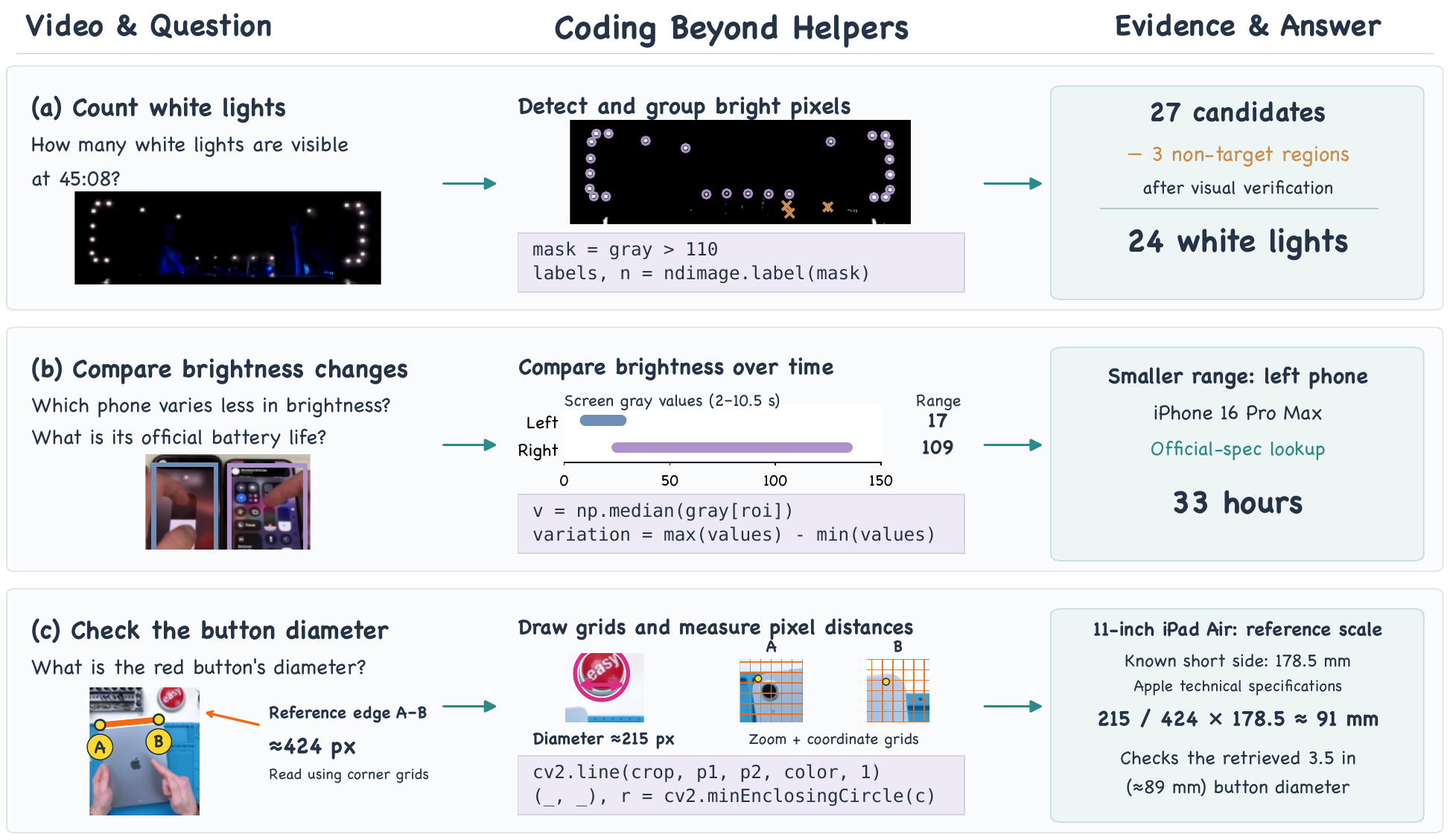}
\vspace{-4pt}
\caption{\textbf{Coding beyond helpers.} (a) Bright-region detection proposes objects to count and verify visually. (b) Screen gray-value ranges identify the less variable phone for a specification lookup. (c) A fitted pixel diameter and known-size reference verify a retrieved product dimension.}
\label{fig:beyond_helpers}
\vspace{-4pt}
\end{figure*}

\raggedbottom

\subsection{How Training Shapes Tool Use}
\label{sec:tool_patterns}
We compare the teacher with the SFT and RL students to examine how training shapes evidence gathering. The teacher uses a broader range of helpers, while the SFT student concentrates on clip viewing, cropping, and single-frame question answering (Figure~\ref{fig:tool_patterns}(a)). RL further favors viewing clips directly, with cropping and single-frame question answering becoming less common.

This shift varies with the question type (Figure~\ref{fig:tool_patterns}(b)). Cropping decreases for event understanding and temporal grounding, yet remains frequent for key information retrieval. This pattern is consistent with preserving local inspection for fine details while favoring video clips for events and temporal relationships.

On VideoDR, the shift extends to how the student seeks external evidence (Figure~\ref{fig:tool_patterns}(c)). After RL, the student makes more Web Search calls and fewer Python calls, with relatively little change in Link Reader use. 

These changes accompany shorter interactions across all benchmarks (Figure~\ref{fig:tool_patterns}(d)). The reduction is much larger for video understanding, while deep research continues to involve longer tool interactions. Together, these patterns show that RL adjusts both evidence-gathering behavior and interaction length in ways that differ across tasks.

\subsection{Programming Beyond the Helpers}
\label{sec:beyond_helpers}
Table~\ref{tab:helper_ablation} shows that Python with VideoPkg outperforms fixed Tool Calling after training. To illustrate what executable code enables beyond predefined tools, Figure~\ref{fig:beyond_helpers} shows agents writing Python to count objects, compare changes over time, and estimate physical dimensions.

To count white stage lights, the agent thresholds pixel brightness and groups adjacent bright pixels into connected components. Filtering by area and position yields 27 candidates. Visual inspection excludes three non-target regions, leaving 24 white lights. Code organizes the candidates for the agent to verify visually.

To identify the phone with the least brightness variation, the agent computes each screen's median grayscale value across frames. Over the comparison interval, the left and right screens have brightness ranges of 17 and 109, respectively. This measurement identifies the less variable phone, for which the agent retrieves an official video-playback battery life of 33 hours.

To check a button's diameter, the agent segments the device and fits an enclosing circle, measuring about 215 pixels. It enlarges the iPad's two upper corners and draws coordinate grids in Python to read a reference edge of about 424 pixels. Using the 11-inch iPad Air's known width of 178.5\,mm, it estimates a diameter of 91\,mm, consistent with the retrieved 3.5-inch specification.

These measurements and visualizations go beyond the predefined tools. Code-as-Action lets agents implement them in Python while using helpers to obtain video evidence.

\subsection{Inference Efficiency}
\label{sec:efficiency}
After RL, our agent generates an average of 774 tokens per video-understanding question. Trajectories average 52.3K tokens, with 208.2K cumulative input tokens per question, below the single-pass 2B baseline's 224K initial visual budget. Under concurrent evaluation on eight H20 GPUs, the agent completes 8.02 questions per minute, including model inference and tool execution, compared with 9.69 for the baseline. This corresponds to about 21\% more processing time per question, a favorable trade-off for improved accuracy on both video-understanding benchmarks.

\section{Conclusion and Limitations}
\label{sec:conclusion}
\label{sec:limitations}
VideoPkg reduces the coding burden of Code-as-Action for small video agents while preserving the flexibility to program beyond predefined tools. Within CAVH, evidence-supported trajectory distillation and subsequent reinforcement learning enable a 2B agent to improve on long-video understanding and video deep research. Action-space comparisons support combining reusable video helpers with flexible Python, while trajectory analyses show how failure handling and RL shape tool use. These gains come with a moderate increase in average processing time. Stronger pretrained models also benefit, with larger gains for small models that struggle to write complete video-processing code. Our training data remain limited, and expanding them may further improve performance.

\clearpage
\section*{LLM Usage Statement}
We use ChatGPT to assist with manuscript preparation, including grammar checking, language polishing, and improving clarity. As described in Section~\ref{sec:experiments}, Qwen3.8-27B generates teacher trajectories and assesses whether answers are supported by the collected evidence, while Qwen3.8-max evaluates the semantic consistency between predicted and reference answers for open-ended questions. These models serve as methodological components of our data construction and evaluation pipeline. The authors take full responsibility for the final manuscript, code, experimental configurations, reported results, and citations.

{
    \small
    \bibliographystyle{ieeenat_fullname}
    \bibliography{main}

\begin{thebibliography}{43}
\providecommand{\natexlab}[1]{#1}
\providecommand{\url}[1]{\texttt{#1}}
\expandafter\ifx\csname urlstyle\endcsname\relax
  \providecommand{\doi}[1]{doi: #1}\else
  \providecommand{\doi}{doi: \begingroup \urlstyle{rm}\Url}\fi

\bibitem[An et~al.(2024)An, Yang, Lu, Zhang, Zeng, Luo, Cao, Liang, Chen, She,
  et~al.]{an2024mc}
Ruichuan An, Sihan Yang, Ming Lu, Renrui Zhang, Kai Zeng, Yulin Luo, Jiajun
  Cao, Hao Liang, Ying Chen, Qi She, et~al.
\newblock {MC-LLaVA}: Multi-concept personalized vision-language model.
\newblock \emph{arXiv preprint arXiv:2411.11706}, 2024.

\bibitem[Bai et~al.(2025)Bai, Cai, Chen, Chen, Chen, Cheng, Deng, Ding, Gao,
  Ge, et~al.]{bai2025qwen3}
Shuai Bai, Yuxuan Cai, Ruizhe Chen, Keqin Chen, Xionghui Chen, Zesen Cheng,
  Lianghao Deng, Wei Ding, Chang Gao, Chunjiang Ge, et~al.
\newblock Qwen3-vl technical report.
\newblock \emph{arXiv preprint arXiv:2511.21631}, 2025.

\bibitem[Chen et~al.(2026{\natexlab{a}})Chen, Huang, Hu, Shi, Li, and
  Zhou]{chen2026sandboxed}
Dongping Chen, Xuanao Huang, Zhihan Hu, Qingyuan Shi, Dianqi Li, and Tianyi
  Zhou.
\newblock Sandboxed coding agents are competitive omni-modal task solvers.
\newblock \emph{arXiv preprint arXiv:2606.00579}, 2026{\natexlab{a}}.

\bibitem[Chen et~al.(2025{\natexlab{a}})Chen, Liu, Huang, Pei, Xu, He, Lu,
  Wang, and Wang]{chen2025cg}
Guo Chen, Yicheng Liu, Yifei Huang, Baoqi Pei, Jilan Xu, Yuping He, Tong Lu,
  Yali Wang, and Limin Wang.
\newblock Cg-bench: Clue-grounded question answering benchmark for long video
  understanding.
\newblock In \emph{International Conference on Learning Representations}, pages
  45647--45682, 2025{\natexlab{a}}.

\bibitem[Chen et~al.(2025{\natexlab{b}})Chen, Xu, Wang, Zhang, and
  Mao]{chen2025training}
Yihan Chen, Benfeng Xu, Xiaorui Wang, Yongdong Zhang, and Zhendong Mao.
\newblock Training llm-based agents with synthetic self-reflected trajectories
  and partial masking.
\newblock \emph{arXiv preprint arXiv:2505.20023}, 2025{\natexlab{b}}.

\bibitem[Chen et~al.(2026{\natexlab{b}})Chen, Duan, Sun, Li, Wang, Zhang, and
  Liu]{Chen2026UniClawBenchAU}
Zhekai Chen, Chengqi Duan, Kaiyue Sun, Bohao Li, Yuqing Wang, Manyuan Zhang,
  and Xihui Liu.
\newblock {UniClawBench}: A universal benchmark for proactive agents on
  real-world tasks.
\newblock \emph{arXiv preprint arXiv:2607.08768}, 2026{\natexlab{b}}.

\bibitem[Chen et~al.(2026{\natexlab{c}})Chen, Wang, Zhang, and
  Liu]{Chen2026MACROAM}
Zhekai Chen, Yuqing Wang, Manyuan Zhang, and Xihui Liu.
\newblock {MACRO}: Advancing multi-reference image generation with structured
  long-context data.
\newblock \emph{arXiv preprint arXiv:2603.25319}, 2026{\natexlab{c}}.

\bibitem[Cho et~al.(2026)Cho, Hachiuma, Badki, Su, Lee, Song, Liu,
  Radhakrishnan, Kim, Wang, et~al.]{cho2026spatialclaw}
Seokju Cho, Ryo Hachiuma, Abhishek Badki, Hang Su, Byung-Kwan Lee, Chan~Hee
  Song, Sifei Liu, Subhashree Radhakrishnan, Seungryong Kim, Yu-Chiang~Frank
  Wang, et~al.
\newblock Spatialclaw: Rethinking action interface for agentic spatial
  reasoning.
\newblock \emph{arXiv preprint arXiv:2606.13673}, 2026.

\bibitem[Duan et~al.(2026)Duan, Sun, Fang, Zhang, Feng, Luo, Liu, Wang, Pei,
  Cai, et~al.]{duan2026codeplot}
Chengqi Duan, Kaiyue Sun, Rongyao Fang, Manyuan Zhang, Yan Feng, Ying Luo,
  Yufang Liu, Ke Wang, Peng Pei, Xunliang Cai, et~al.
\newblock Codeplot-cot: Mathematical visual reasoning by thinking with
  code-driven images.
\newblock In \emph{Proceedings of the IEEE/CVF Conference on Computer Vision
  and Pattern Recognition}, pages 9586--9596, 2026.

\bibitem[Fang et~al.(2026)Fang, Zeng, Huang, Zhao, Huang, Ren, Lu, Ren, Su,
  Wang, et~al.]{fang2026video}
Zhen Fang, Yu Zeng, Wenxuan Huang, Yiming Zhao, Shiting Huang, Tianfei Ren, Qi
  Lu, Qingnan Ren, Qisheng Su, Lionel~Z Wang, et~al.
\newblock Video-deepresearch: Towards the next-generation multimodal
  deepresearch agent.
\newblock \emph{arXiv preprint arXiv:2608.03979}, 2026.

\bibitem[Feng et~al.(2026)Feng, Xu, Chen, Dai, Wu, Li, Zeng, Xie, Liang, Lu,
  and Zhang]{feng2026m2amultimodalmemoryagent}
Junyu Feng, Binxiao Xu, Jiayi Chen, Mengyu Dai, Cenyang Wu, Haodong Li, Bohan
  Zeng, Yunliu Xie, Hao Liang, Ming Lu, and Wentao Zhang.
\newblock {M2A}: Multimodal memory agent with dual-layer hybrid memory for
  long-term personalized interactions.
\newblock \emph{arXiv preprint arXiv:2602.07624}, 2026.

\bibitem[Gao et~al.(2026)Gao, Bao, Peng, Li, Huang, Liu, Li, Gan, Hu, Xie,
  et~al.]{gao2026videosearcher}
Zhenkun Gao, Yicheng Bao, Jinlong Peng, Xueheng Li, Theo Huang, Bangwei Liu,
  Kunquan Li, Zhenye Gan, Tao Hu, Chengjun Xie, et~al.
\newblock Videosearcher: Empowering video deep research with multi-tool agentic
  reasoning via reinforcement learning.
\newblock \emph{arXiv preprint arXiv:2607.02927}, 2026.

\bibitem[Gupta and Kembhavi(2023)]{gupta2023visual}
Tanmay Gupta and Aniruddha Kembhavi.
\newblock Visual programming: Compositional visual reasoning without training.
\newblock In \emph{2023 IEEE/CVF Conference on Computer Vision and Pattern
  Recognition (CVPR)}, pages 14953--14962. IEEE, 2023.

\bibitem[Hu et~al.(2024)Hu, Shi, Fu, Roth, Ostendorf, Zettlemoyer, Smith, and
  Krishna]{hu2024visual}
Yushi Hu, Weijia Shi, Xingyu Fu, Dan Roth, Mari Ostendorf, Luke Zettlemoyer,
  Noah~A Smith, and Ranjay Krishna.
\newblock Visual sketchpad: Sketching as a visual chain of thought for
  multimodal language models.
\newblock \emph{Advances in Neural Information Processing Systems},
  37:\penalty0 139348--139379, 2024.

\bibitem[Huang et~al.(2025)Huang, Ji, Rajan, Cai, Xiao, Wang, Hu, and
  Lee]{huang2025visualtoolagent}
Zeyi Huang, Yuyang Ji, Anirudh~Sundara Rajan, Zefan Cai, Wen Xiao, Haohan Wang,
  Junjie Hu, and Yong~Jae Lee.
\newblock Visualtoolagent (vista): A reinforcement learning framework for
  visual tool selection.
\newblock \emph{arXiv preprint arXiv:2505.20289}, 2025.

\bibitem[Jain et~al.(2026)Jain, Li, Ma, Zhang, Kim, Lee, Tripathi, Gupta,
  Clark, Shi, et~al.]{jain2026sage}
Jitesh Jain, Jialuo Li, Zixian Ma, Jieyu Zhang, Chris~Dongjoo Kim, Sangho Lee,
  Rohun Tripathi, Tanmay Gupta, Christopher Clark, Humphrey Shi, et~al.
\newblock Sage: Training smart any-horizon agents for long video reasoning with
  reinforcement learning.
\newblock In \emph{Proceedings of the IEEE/CVF Conference on Computer Vision
  and Pattern Recognition}, pages 41478--41488, 2026.

\bibitem[Li et~al.(2026{\natexlab{a}})Li, Chen, Han, Wang, Yin, Gong, Li,
  Zhang, and Wang]{li2026videothinker}
Chenglin Li, Qianglong Chen, Feng Han, Yikun Wang, Xingxi Yin, Yan Gong, Ruilin
  Li, Yin Zhang, and Jiaqi Wang.
\newblock Videothinker: Building agentic videollms with llm-guided tool
  reasoning.
\newblock \emph{arXiv preprint arXiv:2601.15724}, 2026{\natexlab{a}}.

\bibitem[Li et~al.(2026{\natexlab{b}})Li, Han, Wang, Li, Dong, Hou, Li, Chen,
  Tao, Tong, et~al.]{li2026videopro}
Chenglin Li, Feng Han, Yikun Wang, Ruilin Li, Shuai Dong, Haowen Hou, Haitao
  Li, Qianglong Chen, Feng Tao, Jingqi Tong, et~al.
\newblock Videopro: Adaptive program reasoning for long video understanding.
\newblock In \emph{Proceedings of the 64th Annual Meeting of the Association
  for Computational Linguistics (Volume 1: Long Papers)}, pages 7497--7513,
  2026{\natexlab{b}}.

\bibitem[Li et~al.(2026{\natexlab{c}})Li, Li, Shen, Liu, Chang, and
  Shan]{li2026lenswalk}
Keliang Li, Yansong Li, Hongze Shen, Mengdi Liu, Hong Chang, and Shiguang Shan.
\newblock Lenswalk: Agentic video understanding by planning how you see in
  videos.
\newblock \emph{arXiv preprint arXiv:2603.24558}, 2026{\natexlab{c}}.

\bibitem[Lin et~al.(2026)Lin, Wu, Liu, Sun, Wang, Yu, Luo, Liu, and
  Barsoum]{lin2026videoseek}
Jingyang Lin, Jialian Wu, Jiang Liu, Ximeng Sun, Ze Wang, Xiaodong Yu, Jiebo
  Luo, Zicheng Liu, and Emad Barsoum.
\newblock Videoseek: Long-horizon video agent with tool-guided seeking.
\newblock \emph{arXiv preprint arXiv:2603.20185}, 2026.

\bibitem[Liu et~al.(2026)Liu, Yu, Chang, Huang, Zhang, Lian, Dang, Xu, Hu, Hou,
  et~al.]{liu2026watching}
Chengwen Liu, Xiaomin Yu, Zhuoyue Chang, Zhe Huang, Shuo Zhang, Heng Lian,
  Jisheng Dang, Rui Xu, Sen Hu, Jianheng Hou, et~al.
\newblock Watching, reasoning, and searching: A video deep research benchmark
  on open web for agentic video reasoning.
\newblock \emph{arXiv preprint arXiv:2601.06943}, 2026.

\bibitem[Liu et~al.(2024)Liu, Zeng, Ren, Li, Zhang, Yang, Jiang, Li, Yang, Su,
  et~al.]{liu2024grounding}
Shilong Liu, Zhaoyang Zeng, Tianhe Ren, Feng Li, Hao Zhang, Jie Yang, Qing
  Jiang, Chunyuan Li, Jianwei Yang, Hang Su, et~al.
\newblock Grounding dino: Marrying dino with grounded pre-training for open-set
  object detection.
\newblock In \emph{European conference on computer vision}, pages 38--55.
  Springer, 2024.

\bibitem[Liu et~al.(2025)Liu, Zang, Zou, Liang, Dong, Cao, Duan, Lin, and
  Wang]{liu2025visual}
Ziyu Liu, Yuhang Zang, Yushan Zou, Zijian Liang, Xiaoyi Dong, Yuhang Cao,
  Haodong Duan, Dahua Lin, and Jiaqi Wang.
\newblock Visual agentic reinforcement fine-tuning.
\newblock \emph{arXiv preprint arXiv:2505.14246}, 2025.

\bibitem[Menon et~al.(2025)Menon, Iscen, Nagrani, Weyand, Vondrick, and
  Schmid]{menon2025caviar}
Sachit Menon, Ahmet Iscen, Arsha Nagrani, Tobias Weyand, Carl Vondrick, and
  Cordelia Schmid.
\newblock Caviar: Critic-augmented video agentic reasoning.
\newblock \emph{arXiv preprint arXiv:2509.07680}, 2025.

\bibitem[Qi et~al.(2025)Qi, Ding, Wang, Bai, Lv, Hong, Bin, Hou, Li, Dong,
  et~al.]{qi2025cogcom}
Ji Qi, Ming Ding, Weihan Wang, Yushi Bai, Qingsong Lv, Wenyi Hong, Xu Bin, Lei
  Hou, Juanzi Li, Yuxiao Dong, et~al.
\newblock Cogcom: A visual language model with chain-of-manipulations
  reasoning.
\newblock In \emph{International Conference on Learning Representations}, pages
  11090--11110, 2025.

\bibitem[Qwen(2026{\natexlab{a}})]{Qwen-3.8-27B}
Qwen.
\newblock Qwen3.8-27b.
\newblock \url{https://huggingface.co/Qwen/Qwen3.8-27B}, 2026{\natexlab{a}}.

\bibitem[Qwen(2026{\natexlab{b}})]{Qwen-3.8-max}
Qwen.
\newblock Qwen3.8-max: A new bar for coding and cowork.
\newblock \url{https://qwen.ai/blog?id=qwen3.8}, 2026{\natexlab{b}}.

\bibitem[Radford et~al.(2023)Radford, Kim, Xu, Brockman, McLeavey, and
  Sutskever]{radford2023robust}
Alec Radford, Jong~Wook Kim, Tao Xu, Greg Brockman, Christine McLeavey, and
  Ilya Sutskever.
\newblock Robust speech recognition via large-scale weak supervision.
\newblock In \emph{International conference on machine learning}, pages
  28492--28518. PMLR, 2023.

\bibitem[Rauf et~al.(2026)Rauf, Hasssan, and Slabaugh]{rauf2026hpp}
Awais Rauf, Ahmed Hasssan, and Greg Slabaugh.
\newblock Hpp: Hierarchical programmatic probing for long video understanding
  by decoupling perception and reasoning.
\newblock \emph{arXiv preprint arXiv:2606.21734}, 2026.

\bibitem[Soucek and Lokoc(2024)]{soucek2024transnet}
Tom{\'a}s Soucek and Jakub Lokoc.
\newblock Transnet v2: An effective deep network architecture for fast shot
  transition detection.
\newblock In \emph{Proceedings of the 32nd ACM international conference on
  multimedia}, pages 11218--11221, 2024.

\bibitem[Sur{\'\i}s et~al.(2023)Sur{\'\i}s, Menon, and
  Vondrick]{suris2023vipergpt}
D{\'\i}dac Sur{\'\i}s, Sachit Menon, and Carl Vondrick.
\newblock Vipergpt: Visual inference via python execution for reasoning.
\newblock In \emph{2023 IEEE/CVF International Conference on Computer Vision
  (ICCV)}, pages 11854--11864. IEEE, 2023.

\bibitem[Wang et~al.(2025)Wang, He, Hong, Cheng, Zhang, Qi, Ding, Gu, Huang,
  Xu, et~al.]{wang2025lvbench}
Weihan Wang, Zehai He, Wenyi Hong, Yean Cheng, Xiaohan Zhang, Ji Qi, Ming Ding,
  Xiaotao Gu, Shiyu Huang, Bin Xu, et~al.
\newblock Lvbench: An extreme long video understanding benchmark.
\newblock In \emph{2025 IEEE/CVF International Conference on Computer Vision
  (ICCV)}, pages 22958--22967. IEEE, 2025.

\bibitem[Wang et~al.(2024{\natexlab{a}})Wang, Chen, Yuan, Zhang, Li, Peng, and
  Ji]{wang2024executable}
Xingyao Wang, Yangyi Chen, Lifan Yuan, Yizhe Zhang, Yunzhu Li, Hao Peng, and
  Heng Ji.
\newblock Executable code actions elicit better llm agents.
\newblock \emph{arXiv preprint arXiv:2402.01030}, 2024{\natexlab{a}}.

\bibitem[Wang et~al.(2024{\natexlab{b}})Wang, Zhang, Zohar, and
  Yeung-Levy]{wang2024videoagent}
Xiaohan Wang, Yuhui Zhang, Orr Zohar, and Serena Yeung-Levy.
\newblock Videoagent: Long-form video understanding with large language model
  as agent.
\newblock In \emph{European Conference on Computer Vision}, pages 58--76.
  Springer, 2024{\natexlab{b}}.

\bibitem[Wu et~al.(2024)Wu, Li, Chen, and Li]{wu2024longvideobench}
Haoning Wu, Dongxu Li, Bei Chen, and Junnan Li.
\newblock Longvideobench: A benchmark for long-context interleaved
  video-language understanding.
\newblock \emph{Advances in Neural Information Processing Systems},
  37:\penalty0 28828--28857, 2024.

\bibitem[Wu and Xie(2024)]{wu2024v}
Penghao Wu and Saining Xie.
\newblock V*: Guided visual search as a core mechanism in multimodal llms.
\newblock In \emph{2024 IEEE/CVF Conference on Computer Vision and Pattern
  Recognition (CVPR)}, pages 13084--13094. IEEE, 2024.

\bibitem[Yang et~al.(2023)Yang, Li, Wang, Lin, Azarnasab, Ahmed, Liu, Liu,
  Zeng, and Wang]{yang2023mm}
Zhengyuan Yang, Linjie Li, Jianfeng Wang, Kevin Lin, Ehsan Azarnasab, Faisal
  Ahmed, Zicheng Liu, Ce Liu, Michael Zeng, and Lijuan Wang.
\newblock Mm-react: Prompting chatgpt for multimodal reasoning and action.
\newblock \emph{arXiv preprint arXiv:2303.11381}, 2023.

\bibitem[Yu et~al.(2026)Yu, Zhang, Zhu, Yuan, Zuo, Yue, Dai, Fan, Liu, Liu,
  et~al.]{yu2026dapo}
Qiying Yu, Zheng Zhang, Ruofei Zhu, Yufeng Yuan, Xiaochen Zuo, Yu Yue, Weinan
  Dai, Tiantian Fan, Gaohong Liu, Lingjun Liu, et~al.
\newblock Dapo: An open-source llm reinforcement learning system at scale.
\newblock \emph{Advances in Neural Information Processing Systems},
  38:\penalty0 113222--113244, 2026.

\bibitem[Yuan et~al.(2025)Yuan, Liu, Zhou, Qian, Shu, Sebe, Wen, and
  Dou]{yuan2025videoexplorer}
Huaying Yuan, Zheng Liu, Junjie Zhou, Hongjin Qian, Yan Shu, Nicu Sebe, Ji-Rong
  Wen, and Zhicheng Dou.
\newblock Videoexplorer: Think with videos for agentic long-video
  understanding.
\newblock \emph{arXiv preprint arXiv:2506.10821}, 2025.

\bibitem[Zheng et~al.(2026{\natexlab{a}})Zheng, An, Lin, Liu, Yang, Zhang, Li,
  Zhang, Zhang, Li, et~al.]{zheng2026pearl}
Yuanhong Zheng, Ruichuan An, Xiaopeng Lin, Yuxing Liu, Sihan Yang, Huanyu
  Zhang, Haodong Li, Qintong Zhang, Renrui Zhang, Guopeng Li, et~al.
\newblock {PEARL}: Personalized streaming video understanding model.
\newblock \emph{arXiv preprint arXiv:2603.20422}, 2026{\natexlab{a}}.

\bibitem[Zheng et~al.(2026{\natexlab{b}})Zheng, Yang, Hong, Zhao, Xu, Yang, and
  Shen]{zheng2026deepeyes}
Ziwei Zheng, Minghao Yang, Jack Hong, Chenxiao Zhao, Guohai Xu, Le Yang, and
  Chao Shen.
\newblock Deepeyes: Incentivizing" thinking with images" via reinforcement
  learning.
\newblock In \emph{International Conference on Learning Representations}, pages
  126775--126798, 2026{\natexlab{b}}.

\bibitem[Zhi et~al.(2025)Zhi, Wu, Li, Li, Shao, Zhou,
  et~al.]{zhi2025videoagent2}
Zhuo Zhi, Qiangqiang Wu, Wenbo Li, Yinchuan Li, Kun Shao, Kaiwen Zhou, et~al.
\newblock Videoagent2: Enhancing the llm-based agent system for long-form video
  understanding by uncertainty-aware cot.
\newblock \emph{arXiv preprint arXiv:2504.04471}, 2025.

\bibitem[Zhu et~al.(2024)Zhu, Lin, Ning, Yan, Cui, HongFa, Pang, Jiang, Zhang,
  Li, et~al.]{zhu2024languagebind}
Bin Zhu, Bin Lin, Munan Ning, Yang Yan, Jiaxi Cui, WANG HongFa, Yatian Pang,
  Wenhao Jiang, Junwu Zhang, Zongwei Li, et~al.
\newblock Languagebind: Extending video-language pretraining to n-modality by
  language-based semantic alignment.
\newblock In \emph{International Conference on Learning Representations}, pages
  9588--9608, 2024.

\end{thebibliography}
}

\clearpage
\appendix
\section{Implementation Details}
\label{sec:supp_implementation}
\subsection{VideoPkg Interface}
\label{sec:supp_interface}
VideoPkg provides ten helpers for temporally navigating videos, retrieving relevant clips, obtaining perceptual observations, and inspecting fine-grained visual evidence. The package is imported as \texttt{import videopkg as vp}. All helpers share a structured return format containing \texttt{ok}, \texttt{data}, \texttt{artifacts}, \texttt{warnings}, \texttt{state\_version}, and \texttt{error}. The \texttt{data} field stores function-specific results, while \texttt{artifacts} records generated files and their metadata. Callers should check \texttt{ok} before using a result.

Table~\ref{tab:supp_helpers} lists the ten helpers, their full signatures, returned data, and example calls.

\begin{table*}[t]
\centering
\caption{VideoPkg helper interface. Calls use the prefix \texttt{vp.} after importing \texttt{videopkg as vp}. An asterisk marks keyword-only arguments. All results use the structured envelope described in Section~\ref{sec:supp_interface}.}
\label{tab:supp_helpers}
\small
\setlength{\tabcolsep}{4pt}
\renewcommand{\arraystretch}{1.12}
\begin{tabularx}{\textwidth}{@{}p{0.40\textwidth} >{\raggedright\arraybackslash}X p{0.24\textwidth}@{}}
\toprule
\textbf{Interface} & \textbf{Operation and returned data} & \textbf{Example} \\
\midrule
\parbox[t]{\linewidth}{\ttfamily\raggedright vp.list\_clips(*, active\_only=True)} & Returns registered clips, including their IDs, global temporal boundaries, active status, parent--child relationships, and availability of cached perceptual results. & \parbox[t]{\linewidth}{\ttfamily\raggedright vp.list\_clips()} \\
\midrule
\parbox[t]{\linewidth}{\ttfamily\raggedright vp.split\_clips(\newline clip\_ids, *, strategy, start=None,\newline end=None, k=None,\newline time\_mode="global")} & Creates child clips using a specified temporal range, uniform partitioning, or detected shot boundaries. The result includes newly created clips, deactivated parents, and the updated active-clip list. & \parbox[t]{\linewidth}{\ttfamily\raggedright vp.split\_clips(\newline ["root"],\newline strategy="range",\newline start=10, end=14)} \\
\midrule
\parbox[t]{\linewidth}{\ttfamily\raggedright vp.search\_clips(\newline query, *, source="visual", top\_k=5,\newline clip\_ids=None)} & Ranks clips using visual embeddings, generated captions, or speech transcripts. Each hit includes its clip ID, temporal boundaries, relevance score, and associated evidence. & \parbox[t]{\linewidth}{\ttfamily\raggedright vp.search\_clips(\newline "a red car", top\_k=3)} \\
\midrule
\parbox[t]{\linewidth}{\ttfamily\raggedright vp.describe\_clip(\newline clip\_id, *, force=False)} & Generates or retrieves a cached clip caption. Its result contains the caption, clip ID, global temporal range, and cache status. & \parbox[t]{\linewidth}{\ttfamily\raggedright vp.describe\_clip(\newline "root")} \\
\midrule
\parbox[t]{\linewidth}{\ttfamily\raggedright vp.transcribe\_clip(\newline clip\_id, *, force=False)} & Returns recognized speech, timestamped segments, cache status, and an indication of whether speech was detected. Segment timestamps are expressed in global video time. & \parbox[t]{\linewidth}{\ttfamily\raggedright vp.transcribe\_clip(\newline "clip\_1")} \\
\midrule
\parbox[t]{\linewidth}{\ttfamily\raggedright vp.build\_overview(\newline clip\_id, output\_path, *, k=12)} & Creates a labeled collage of sampled frames and returns their global timestamps together with the image artifact. The number of sampled frames is capped at 64. & \parbox[t]{\linewidth}{\ttfamily\raggedright vp.build\_overview(\newline "root",\newline "overview.png", k=12)} \\
\midrule
\parbox[t]{\linewidth}{\ttfamily\raggedright vp.watch\_clip(\newline clip\_id, output\_path, *, start=None,\newline end=None, time\_mode="global",\newline fps=None, downsample=False)} & Exports a video observation. The result records its global boundaries, encoded frame rate, sampling information, and video artifact. & \parbox[t]{\linewidth}{\ttfamily\raggedright vp.watch\_clip(\newline "root", "clip.mp4",\newline start=10, end=14)} \\
\midrule
\parbox[t]{\linewidth}{\ttfamily\raggedright vp.inspect\_frame(\newline clip\_id, time, question, *,\newline time\_mode="global",\newline output\_path=None)} & Submits a selected frame and a self-contained question to the acting agent's own VLM. It returns a textual answer and the resolved global timestamp, optionally saving the frame. & \parbox[t]{\linewidth}{\ttfamily\raggedright vp.inspect\_frame(\newline "root", 12, "What text\newline is printed on the red\newline car?")} \\
\midrule
\parbox[t]{\linewidth}{\ttfamily\raggedright vp.locate\_in\_frame(\newline clip\_id, time, target, *,\newline time\_mode="global",\newline output\_path=None, draw\_boxes=True)} & Detects a target object in a selected frame. It returns regions with labels, confidence scores, and normalized bounding boxes in [x1, y1, x2, y2] format, optionally saving an annotated image. & \parbox[t]{\linewidth}{\ttfamily\raggedright vp.locate\_in\_frame(\newline "root", 12, "a red\newline car")} \\
\midrule
\parbox[t]{\linewidth}{\ttfamily\raggedright vp.crop\_frame(\newline clip\_id, time, bbox, output\_path, *,\newline time\_mode="global", upscale\_to=768)} & Extracts a region from a selected frame and returns the image artifact, validated box, and global timestamp. Coordinates are normalized to [0, 1]; degenerate boxes are rejected. Small crops are enlarged toward the requested long-edge resolution. & \parbox[t]{\linewidth}{\ttfamily\raggedright vp.crop\_frame(\newline "root", 12, [0.2, 0.3,\newline 0.7, 0.8], "car.png")} \\
\bottomrule
\end{tabularx}
\end{table*}

\paragraph{Clip identities and timestamps.}
The initial clip, root, spans the source video. Clip IDs identify registered temporal intervals. Intervals use half-open boundaries [start, end) in seconds. Identical intervals are deduplicated, and a parent becomes inactive when fully partitioned. Agents use the clip IDs returned by the runtime. The created field of a split result is strategy-dependent, whereas active\_clips consistently provides the current clip IDs and boundaries.

Helper timestamps are global by default. Setting time\_mode="clip" interprets an input timestamp relative to the selected clip. A returned video observation has a zero-based playback clock, so its reported global start time must be added when mapping a playback timestamp back to the original video. The sandbox file video.mp4 is distinct from the clip ID root.

\paragraph{Caching and cross-turn persistence.}
Clip registrations, workspace files, and cached perceptual results persist across actions within a session. Each action executes in a fresh Python process, so variables are initialized and modules imported within each action. Captions and transcripts can be explicitly recomputed using force=True. ASR caching incorporates source-file identity and the temporal interval; shot-detection caching additionally depends on sampling and threshold settings. Host-side model weights are reused across calls. Output paths are restricted to the session workspace, with absolute paths, parent-directory traversal, and unsafe symlink resolution rejected.
\subsection{Execution Environment and Backends}
\paragraph{Isolated Python execution.}
Python actions run in a per-sample container with no direct network access or exposed GPU devices. The sandbox configuration described here allocates one CPU, 512 MiB of memory, a 128-process limit, and a 64 MiB temporary filesystem. The container root filesystem is read-only, while the session workspace is writable. The source video is available as video.mp4, and files created in the workspace persist across actions.

The python tool accepts a source-code string and an optional timeout\_s argument, with a default of 1,800 seconds and an allowed range of 1--3,600 seconds. The enclosing execution budget may further restrict this duration. The SFT data-export configuration separately retains sequences of up to 20 assistant turns and 81,920 tokens (80K). This is a data-export limit rather than the per-action timeout or the evaluation interaction-round limit. Standard output and standard error are each bounded at 1 MiB. Artifact transfer is limited to 192 MiB per file and 384 MiB in aggregate.

\paragraph{Returning observations to the main model.}
To return visual observations to the main model, Python code calls publish\_image(path) or publish\_video(path) from agent\_io. The host validates the published files and attaches their contents to the tool response as image or video observation blocks. The publish\_file(path) function returns file metadata. Speech is returned as transcription text; exported observation videos omit the audio track.

Video observations consist of sampled source frames. The watch\_clip implementation defaults to 2 fps, caps requested frame rates at 10 fps, and adapts sampling to a nominal 120-frame budget. Frame-level inspection and cropping operate at the requested source-video timestamp, allowing the agent to examine details that may be absent from a coarse overview.

\paragraph{Perception models.}
Both Python-only and Python with VideoPkg use the same perception-model weights and inference settings described below. Speech recognition uses openai/whisper-base, implemented through a shared host-side Transformers pipeline with fp16 inference, 30-second chunks, a 5-second stride, batch size 8, and timestamped output. Object localization uses IDEA-Research/grounding-dino-tiny, with configured box and text thresholds of 0.30 and 0.25. Visual clip retrieval uses LanguageBind\_Video\_FT, with eight uniformly sampled frames per clip, 768-dimensional normalized embeddings, cosine similarity, and a 77-token text input. Shot-boundary detection uses TransNetV2 on 48 $\times$ 27 frames sampled at 8 fps, with a threshold of 0.5. Clip description and frame understanding use the same VLM as the acting agent, as described in the main paper.

\paragraph{Perception-model access in Python-only.}
Python-only provides compatibility interfaces for Whisper, Grounding DINO, LanguageBind, and TransNetV2. A local bridge forwards inference requests to the same host-side models used by VideoPkg. Model weights and GPU inference remain on the host.

For LanguageBind, the agent extracts and samples video frames, obtains video and text embeddings through the compatibility interface, computes their similarities, and ranks candidate temporal segments. For TransNetV2, the agent submits video frames to obtain per-frame shot-boundary predictions, then converts those predictions into temporal intervals using the sampling timestamps.

The agent manages clip IDs, global timestamp conversion, retrieval indices, and cross-turn result caches in its Python code. Both settings therefore provide access to the same four perception models, while Python-only requires the agent to organize the underlying processing workflow and VideoPkg provides high-level video operations that can be composed directly.

The Whisper and Grounding DINO interfaces support the following calls:
\begin{lstlisting}
whisper.load_model(...).transcribe(path)
transformers.pipeline(
    "zero-shot-object-detection", ...)
\end{lstlisting} These interfaces use the same host-side models and inference settings as VideoPkg. In particular, the Whisper interface uses the shared ASR pipeline with 30-second chunks, a 5-second stride, fp16 inference, and batch size 8. Timestamps are relative to the supplied file, so manually extracted audio requires an offset to recover global video time. Object detection returns absolute pixel coordinates, whereas \texttt{vp.locate\_in\_frame} returns normalized coordinates. Python-only returns images through \texttt{agent\_io} for interpretation by the main model.

\paragraph{Web Search and Link Reader.}
Web access is implemented by host-side tools outside the network-isolated Python container. web\_search(query, search\_type="search", num=10) uses Google search through Serper, with at most 20 results per request. Supported modes include web, image, Lens, news, video, places, shopping, scholar, and patent search. Lens queries can identify an image URL, a session image filename, or a global video timestamp; the host resolves the corresponding image before issuing the request.

link\_reader(url) uses Jina Reader to retrieve page content. In the final Web-teacher configuration, it returns the cleaned page text directly, preserves anchor text while removing inline links, and truncates output at 8,000 characters with an explicit truncation marker.

\clearpage
\onecolumn
\raggedbottom
\subsection{Examples of the Three Action Spaces}
\label{sec:supp_action_examples}
All three examples transcribe speech from 10--14 seconds and crop the red car at 12 seconds for the main model. VideoPkg inputs use global timestamps. The Python examples select the highest-confidence detection.

\paragraph{Tool Calling.}
Each JSON object is a separate call, with dependent calls issued after receiving the required results. The clip ID \texttt{clip\_1} and normalized box below are illustrative and are replaced by runtime results. The crop tool manages the output file and returns the image automatically.
\begin{lstlisting}[basicstyle=\ttfamily\footnotesize,frame=single,rulecolor=\color{black!25},framesep=5pt]
{"name": "split_clips", "arguments": {"clip_ids": ["root"], "strategy": "range", "start": 10, "end": 14}}
{"name": "transcribe_clip", "arguments": {"clip_id": "clip_1"}}
{"name": "locate_in_frame", "arguments": {"clip_id": "clip_1", "time": 12, "target": "a red car"}}
{"name": "crop_frame", "arguments": {"clip_id": "clip_1", "time": 12, "bbox": [0.2, 0.3, 0.7, 0.8], "upscale_to": 768}}
\end{lstlisting}
\smallskip
\noindent\begin{minipage}[t]{0.485\textwidth}
\textbf{Python-only.}\par\smallskip
Code is submitted to \texttt{python}. Whisper and DINO run on the host GPU through compatibility interfaces.
\begin{lstlisting}[language=Python,basicstyle=\ttfamily\footnotesize,keywordstyle=\bfseries,commentstyle=\itshape,frame=single,rulecolor=\color{black!25},framesep=5pt]
import subprocess
from PIL import Image
import whisper
from transformers import pipeline
from agent_io import publish_image
# Extract speech and the selected frame.
subprocess.run(["ffmpeg", "-y", "-ss", "10",
     "-i", "video.mp4", "-t", "4",
     "-vn", "-ar", "16000", "-ac", "1",
     "speech.wav"],
    check=True, capture_output=True)
subprocess.run(["ffmpeg", "-y", "-ss", "12",
     "-i", "video.mp4", "-frames:v", "1",
     "frame.png"],
    check=True, capture_output=True)
asr = whisper.load_model("base").transcribe(
    "speech.wav")
for segment in asr["segments"]:
    segment["start"] += 10
    segment["end"] += 10
print(asr)
detector = pipeline(
    "zero-shot-object-detection",
    model="IDEA-Research/grounding-dino-tiny")
detections = detector(
    "frame.png", candidate_labels=["a red car"])
print(detections)
if detections:
    box = max(detections,
              key=lambda x: x["score"])["box"]
    crop = Image.open("frame.png").crop(
        (box["xmin"], box["ymin"],
         box["xmax"], box["ymax"]))
    if max(crop.size) < 768:
        scale = 768 / max(crop.size)
        size = tuple(max(1, round(v * scale))
                     for v in crop.size)
        crop = crop.resize(size)
    crop.save("car.png")
    publish_image("car.png")
else:
    print("No matching object detected.")
\end{lstlisting}
\end{minipage}\hfill
\begin{minipage}[t]{0.485\textwidth}
\textbf{Python with VideoPkg.}\par\smallskip
Code is submitted to \texttt{python}. Helpers handle extraction, timestamps, detection, and cropping.
\begin{lstlisting}[language=Python,basicstyle=\ttfamily\footnotesize,keywordstyle=\bfseries,commentstyle=\itshape,frame=single,rulecolor=\color{black!25},framesep=5pt]
import videopkg as vp
from agent_io import publish_image
result = vp.split_clips(
    ["root"], strategy="range", start=10, end=14
)
assert result["ok"], result
clip_id = next(
    clip["id"]
    for clip in result["data"]["active_clips"]
    if abs(clip["origin_start"] - 10) < 1e-6
    and abs(clip["origin_end"] - 14) < 1e-6
)
# Transcript timestamps are global.
asr = vp.transcribe_clip(clip_id)
assert asr["ok"], asr
print(asr["data"])
result = vp.locate_in_frame(
    clip_id, 12, "a red car")
assert result["ok"], result
regions = result["data"]["regions"]
print(regions)
if regions:
    box = max(
        regions,
        key=lambda x: x["confidence"]
    )["bbox"]
    result = vp.crop_frame(
        clip_id, 12, box, "car.png",
        upscale_to=768
    )
    assert result["ok"], result
    publish_image("car.png")
else:
    print("No matching object detected.")
\end{lstlisting}
\end{minipage}

\clearpage
\section{Example Agent Trajectories}
\label{sec:supp_trajectories}
\begin{figure}[!htbp]
\centering
\includegraphics[width=\textwidth,height=0.75\textheight,keepaspectratio]{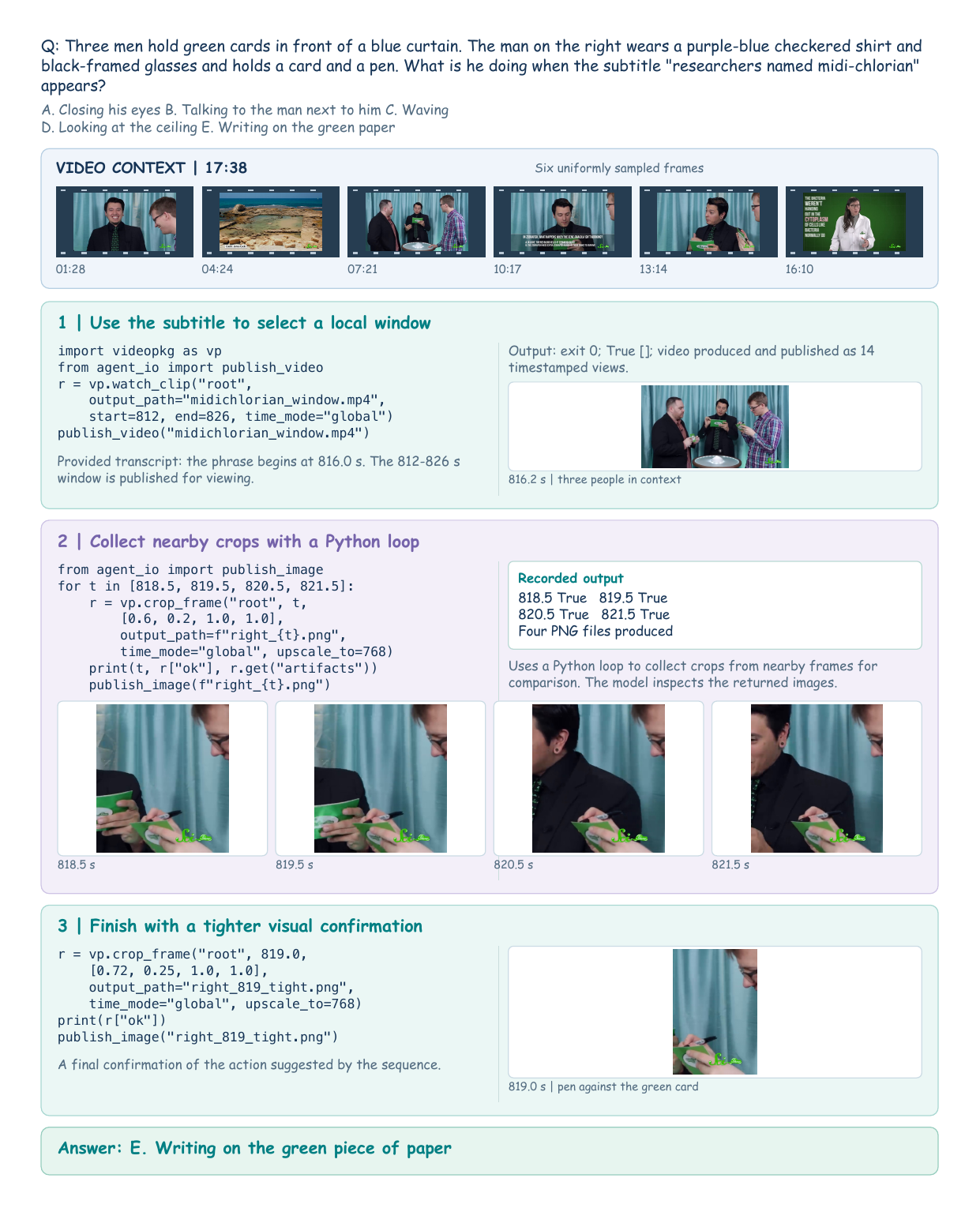}
\caption{Identifying an action on LongVideoBench. The agent uses a subtitle timestamp to inspect the relevant interval, uses a Python loop to collect crops from nearby frames for comparison, and magnifies the hand and card to determine the action.}
\label{fig:supp_action}
\end{figure}

\begin{figure}[!htbp]
\centering
\includegraphics[width=\textwidth,height=0.92\textheight,keepaspectratio]{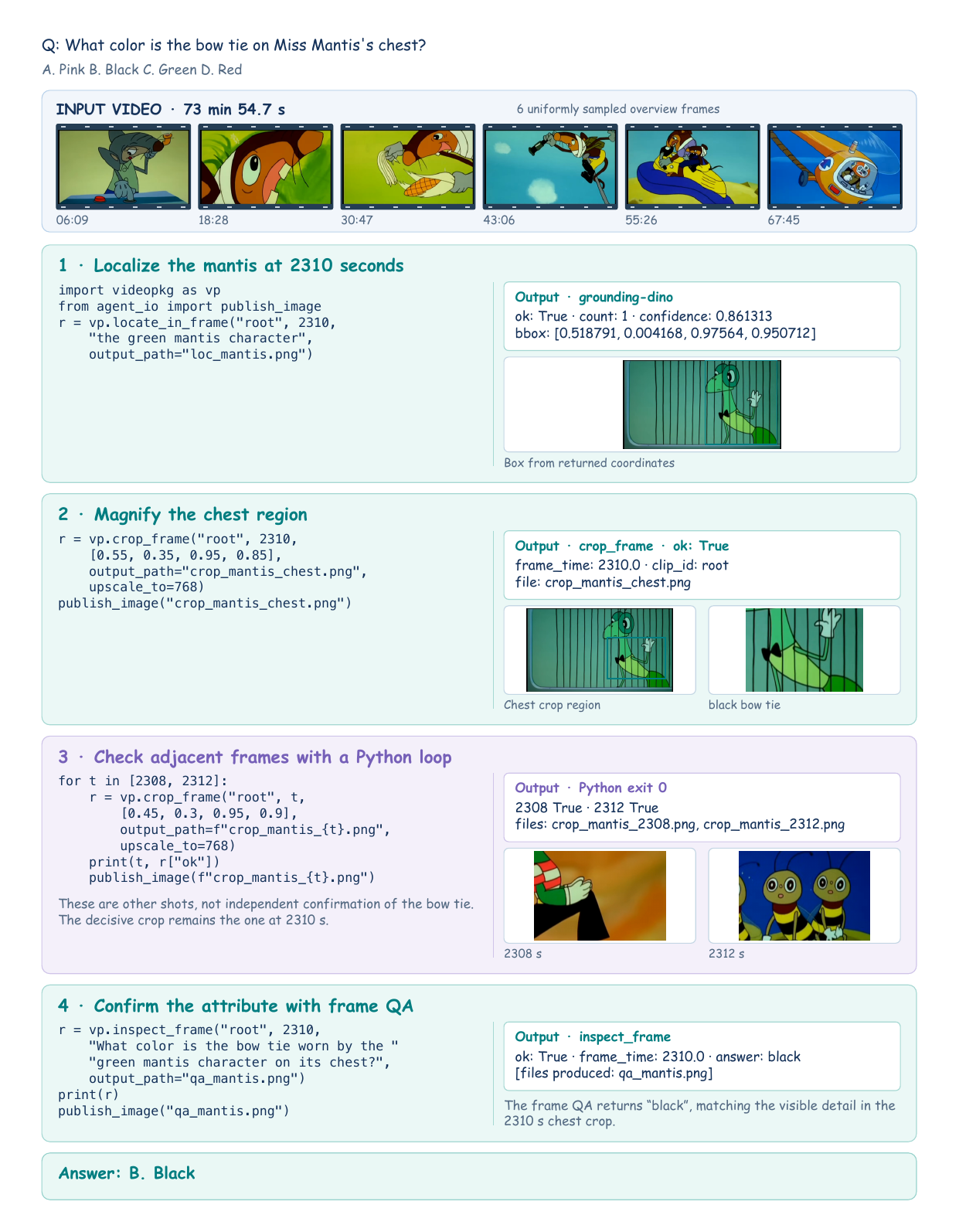}
\caption{Inspecting a small visual attribute on LVBench. The agent locates the character, magnifies its chest region, and checks the bow-tie color with frame-level visual question answering.}
\label{fig:supp_attribute}
\end{figure}

\begin{figure}[!htbp]
\centering
\includegraphics[width=\textwidth,height=0.92\textheight,keepaspectratio]{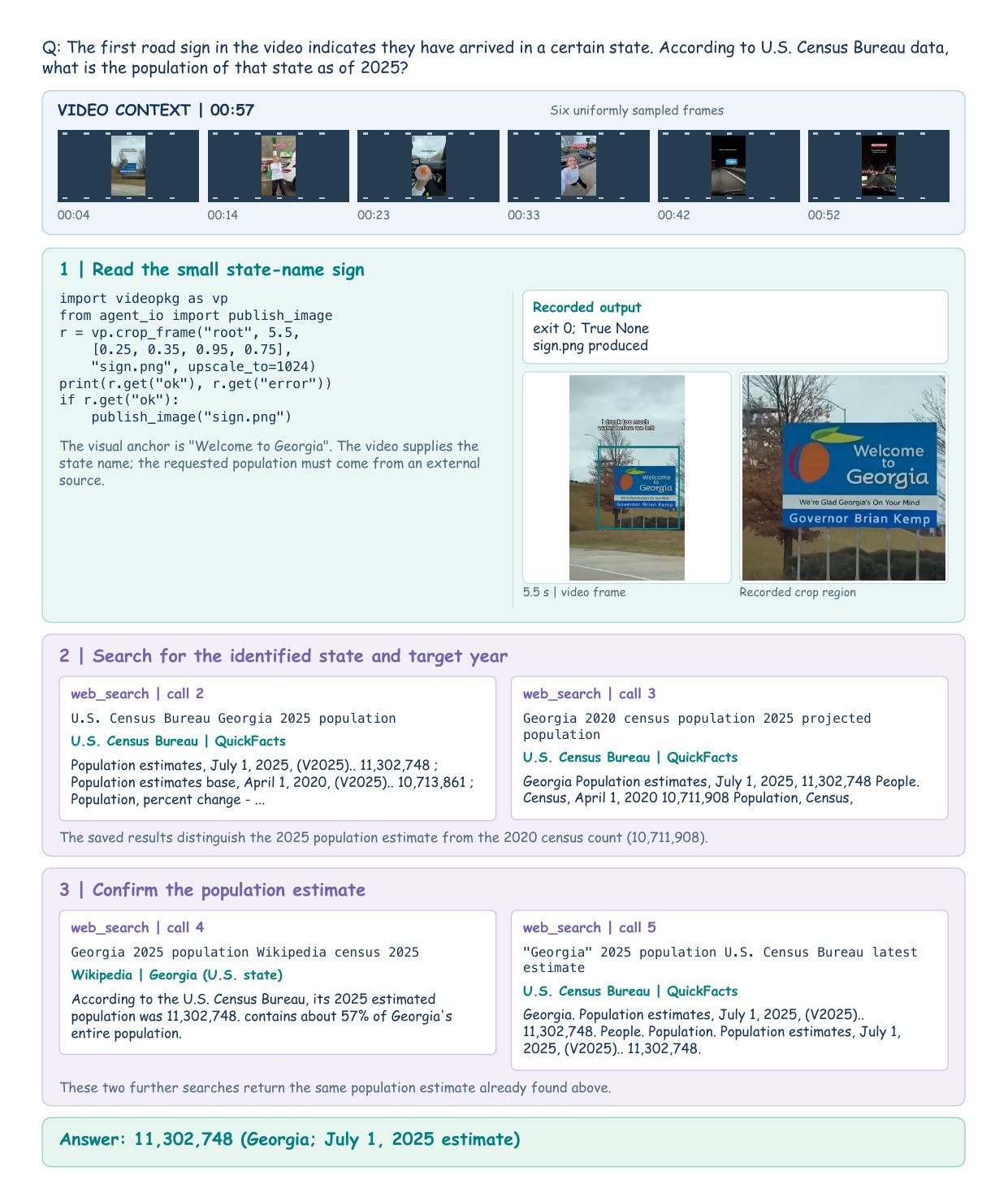}
\caption{Using a visual location cue for web research on VideoDR. The agent crops a road sign to identify the state, then searches for its population estimate and checks the requested reference year.}
\label{fig:supp_state}
\end{figure}

\begin{figure}[!htbp]
\centering
\includegraphics[width=\textwidth,height=0.92\textheight,keepaspectratio]{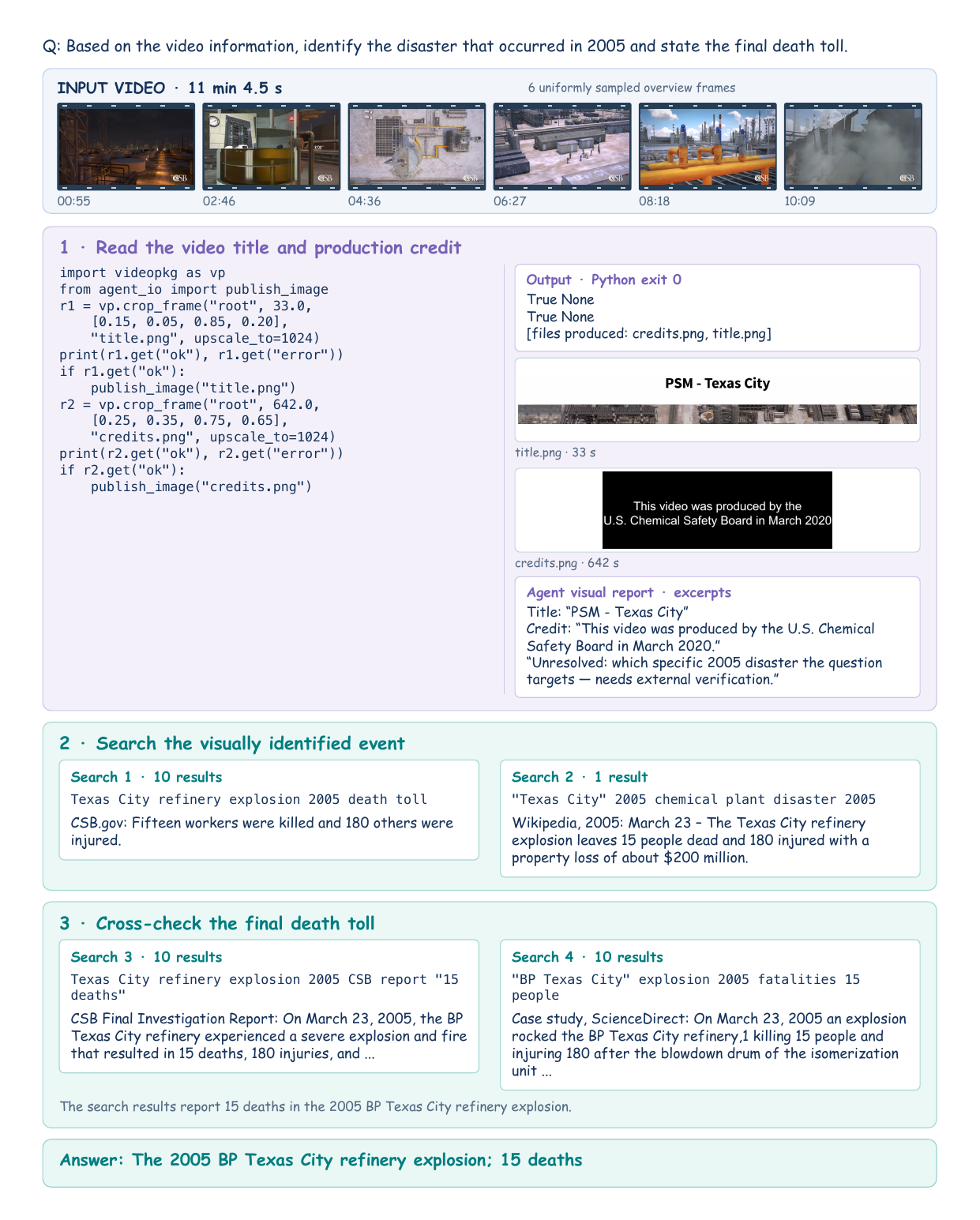}
\caption{Combining video evidence with web search on VideoDR. The agent reads the video title and production credit from targeted crops, then searches for the identified incident and verifies its death toll.}
\label{fig:supp_web}
\end{figure}

Figures~\ref{fig:supp_action}--\ref{fig:supp_web} show how VideoPkg-2B gathers targeted visual evidence and uses it to answer questions. For video understanding, it follows a subtitle timestamp and collects nearby crops with a Python loop to inspect an action (Figure~\ref{fig:supp_action}), or combines object localization, cropping, and frame-level question answering to resolve a small visual attribute (Figure~\ref{fig:supp_attribute}). For video deep research, it reads a road sign or video title to identify what to search for, then checks the requested fact against web results (Figures~\ref{fig:supp_state} and~\ref{fig:supp_web}). These examples illustrate how focused observations support both visual reasoning and subsequent web research. The figures present code and tool-output excerpts. Overview frames and visual annotations are added for presentation.

\clearpage

\clearpage

\clearpage

\clearpage

\section{Prompts}
\label{sec:distillation_prompts}
We provide prompts for teacher trajectory generation, answer correctness checks, and evidence verification. The two distillation prompts each include the VideoPkg interface instructions. Correctness checks compare answers with their references, while evidence checks assess whether the collected observations support those answers. In the judge templates, braced fields are filled at runtime and doubled braces are template escapes.

\paragraph{Prompts across stages.}
We use the detailed prompts below to guide the teacher in collecting evidence and generating distillation trajectories. During student training, we replace these detailed task instructions with short prompts drawn from a pool of 50 variants. At evaluation time, we randomly select one of these 50 short prompts for each question. The detailed distillation prompts are used only for teacher trajectory generation.

\subsection{Video Understanding Distillation Prompt}
\label{sec:prompt_video}
\begin{tcolorbox}[enhanced,breakable,colback=white,colframe=black!30,colbacktitle=black!5,coltitle=black,fonttitle=\small\bfseries,boxrule=0.4pt,arc=1pt,left=6pt,right=6pt,top=5pt,bottom=5pt,pad at break*=3mm,title={Video Understanding Distillation Prompt},title after break={Video Understanding Distillation Prompt (continued)}]
\noindent\begin{minipage}{\linewidth}
\begin{lstlisting}[language={},basicstyle=\ttfamily\fontsize{9}{10}\selectfont,aboveskip=0pt,belowskip=0pt,frame=none,breakatwhitespace=true]
You are a video question-answering agent. Answer the question using evidence from the attached
video and targeted observations obtained through Python with VideoPkg. Your only tool is
python.
\end{lstlisting}
\end{minipage}\par\vspace{3pt}
\noindent\begin{minipage}{\linewidth}
\begin{lstlisting}[language={},basicstyle=\ttfamily\fontsize{9}{10}\selectfont,aboveskip=0pt,belowskip=0pt,frame=none,breakatwhitespace=true]
The attached video provides an overview of the timeline. Its sampled frames may omit brief
events or fine details. Use the overview to identify the relevant person, object, scene, or
event, and obtain more specific observations when needed.
\end{lstlisting}
\end{minipage}\par\vspace{3pt}
\noindent\begin{minipage}{\linewidth}
\begin{lstlisting}[language={},basicstyle=\ttfamily\fontsize{9}{10}\selectfont,aboveskip=0pt,belowskip=0pt,frame=none,breakatwhitespace=true]
Evidence acquisition:
- First determine which instance the question refers to. Similar people, objects, and scenes
  may appear repeatedly. Match the referring cues before inspecting details.
\end{lstlisting}
\end{minipage}\par\vspace{3pt}
\noindent\begin{minipage}{\linewidth}
\begin{lstlisting}[language={},basicstyle=\ttfamily\fontsize{9}{10}\selectfont,aboveskip=0pt,belowskip=0pt,frame=none,breakatwhitespace=true]
- If a timestamped transcript is provided and the question quotes a line, use its timestamp to
  locate the relevant interval. Otherwise, transcribe an appropriate clip when speech is
  needed.
\end{lstlisting}
\end{minipage}\par\vspace{3pt}
\noindent\begin{minipage}{\linewidth}
\begin{lstlisting}[language={},basicstyle=\ttfamily\fontsize{9}{10}\selectfont,aboveskip=0pt,belowskip=0pt,frame=none,breakatwhitespace=true]
- For actions, motion, temporal order, or changes over time, inspect a video interval with
  vp.watch_clip and publish_video. Do not infer an event sequence solely from an isolated
  frame.
\end{lstlisting}
\end{minipage}\par\vspace{3pt}
\noindent\begin{minipage}{\linewidth}
\begin{lstlisting}[language={},basicstyle=\ttfamily\fontsize{9}{10}\selectfont,aboveskip=0pt,belowskip=0pt,frame=none,breakatwhitespace=true]
- For small text, numerical values, object attributes, or spatial details, inspect a clear
  frame or publish a targeted crop.
\end{lstlisting}
\end{minipage}\par\vspace{3pt}
\noindent\begin{minipage}{\linewidth}
\begin{lstlisting}[language={},basicstyle=\ttfamily\fontsize{9}{10}\selectfont,aboveskip=0pt,belowskip=0pt,frame=none,breakatwhitespace=true]
- For counting, examine the relevant scene and, when necessary, cross-check neighboring
  frames. Avoid counting the same object repeatedly across different frames.
\end{lstlisting}
\end{minipage}\par\vspace{3pt}
\noindent\begin{minipage}{\linewidth}
\begin{lstlisting}[language={},basicstyle=\ttfamily\fontsize{9}{10}\selectfont,aboveskip=0pt,belowskip=0pt,frame=none,breakatwhitespace=true]
- Clip search ranks registered clips rather than arbitrary moments. Split the video into
  shorter clips before searching when temporal localization is needed.
\end{lstlisting}
\end{minipage}\par\vspace{3pt}
\noindent\begin{minipage}{\linewidth}
\begin{lstlisting}[language={},basicstyle=\ttfamily\fontsize{9}{10}\selectfont,aboveskip=0pt,belowskip=0pt,frame=none,breakatwhitespace=true]
- Choose the search source that matches the cue: visual for appearance, caption for scene
  descriptions, and subtitle for spoken content. Caption and subtitle search require those
  observations to be generated for the candidate clips first.
\end{lstlisting}
\end{minipage}\par\vspace{3pt}
\noindent\begin{minipage}{\linewidth}
\begin{lstlisting}[language={},basicstyle=\ttfamily\fontsize{9}{10}\selectfont,aboveskip=0pt,belowskip=0pt,frame=none,breakatwhitespace=true]
Tool-use discipline:
- Plan the specific uncertainty that each call should resolve.
\end{lstlisting}
\end{minipage}\par\vspace{3pt}
\noindent\begin{minipage}{\linewidth}
\begin{lstlisting}[language={},basicstyle=\ttfamily\fontsize{9}{10}\selectfont,aboveskip=0pt,belowskip=0pt,frame=none,breakatwhitespace=true]
- Prefer a direct observation at a relevant timestamp over repeated broad descriptions or
  searches.
\end{lstlisting}
\end{minipage}\par\vspace{3pt}
\noindent\begin{minipage}{\linewidth}
\begin{lstlisting}[language={},basicstyle=\ttfamily\fontsize{9}{10}\selectfont,aboveskip=0pt,belowskip=0pt,frame=none,breakatwhitespace=true]
- Publish a generated image or video when you need to inspect its contents. Printing its
  filename or artifact metadata does not reveal its pixels.
\end{lstlisting}
\end{minipage}\par\vspace{3pt}
\noindent\begin{minipage}{\linewidth}
\begin{lstlisting}[language={},basicstyle=\ttfamily\fontsize{9}{10}\selectfont,aboveskip=0pt,belowskip=0pt,frame=none,breakatwhitespace=true]
- Ask neutral, self-contained questions when using vp.inspect_frame. Do not embed a preferred
  answer in the question.
\end{lstlisting}
\end{minipage}\par\vspace{3pt}
\noindent\begin{minipage}{\linewidth}
\begin{lstlisting}[language={},basicstyle=\ttfamily\fontsize{9}{10}\selectfont,aboveskip=0pt,belowskip=0pt,frame=none,breakatwhitespace=true]
- Check whether the returned evidence actually concerns the intended instance and supports the
  requested attribute or event.
\end{lstlisting}
\end{minipage}\par\vspace{3pt}
\noindent\begin{minipage}{\linewidth}
\begin{lstlisting}[language={},basicstyle=\ttfamily\fontsize{9}{10}\selectfont,aboveskip=0pt,belowskip=0pt,frame=none,breakatwhitespace=true]
- If a call fails, inspect the error and correct the arguments or approach. A failed call is
  not evidence about the video.
\end{lstlisting}
\end{minipage}\par\vspace{3pt}
\noindent\begin{minipage}{\linewidth}
\begin{lstlisting}[language={},basicstyle=\ttfamily\fontsize{9}{10}\selectfont,aboveskip=0pt,belowskip=0pt,frame=none,breakatwhitespace=true]
- If observations conflict, revisit the relevant interval rather than selecting whichever
  result matches an expected answer.
\end{lstlisting}
\end{minipage}\par\vspace{3pt}
\noindent\begin{minipage}{\linewidth}
\begin{lstlisting}[language={},basicstyle=\ttfamily\fontsize{9}{10}\selectfont,aboveskip=0pt,belowskip=0pt,frame=none,breakatwhitespace=true]
- Stop collecting observations once the question is sufficiently resolved.
\end{lstlisting}
\end{minipage}\par\vspace{3pt}
\noindent\begin{minipage}{\linewidth}
\begin{lstlisting}[language={},basicstyle=\ttfamily\fontsize{9}{10}\selectfont,aboveskip=0pt,belowskip=0pt,frame=none,breakatwhitespace=true]
Answer the multiple-choice question using the video evidence. Do not select an option merely
because its wording is distinctive or because it seems plausible from general knowledge.
\end{lstlisting}
\end{minipage}\par\vspace{3pt}
\noindent\begin{minipage}{\linewidth}
\begin{lstlisting}[language={},basicstyle=\ttfamily\fontsize{9}{10}\selectfont,aboveskip=0pt,belowskip=0pt,frame=none,breakatwhitespace=true]
Give a concise final response and end with exactly one option letter inside \boxed{}, for
example \boxed{A}. Always provide one boxed option letter, even if uncertain.
\end{lstlisting}
\end{minipage}\par\vspace{3pt}
\noindent\begin{minipage}{\linewidth}
\begin{lstlisting}[language={},basicstyle=\ttfamily\fontsize{9}{10}\selectfont,aboveskip=0pt,belowskip=0pt,frame=none,breakatwhitespace=true]
Python and VideoPkg interface:
Import the package as:
    import videopkg as vp
\end{lstlisting}
\end{minipage}\par\vspace{3pt}
\noindent\begin{minipage}{\linewidth}
\begin{lstlisting}[language={},basicstyle=\ttfamily\fontsize{9}{10}\selectfont,aboveskip=0pt,belowskip=0pt,frame=none,breakatwhitespace=true]
To display generated media:
    from agent_io import publish_image, publish_video
\end{lstlisting}
\end{minipage}\par\vspace{3pt}
\noindent\begin{minipage}{\linewidth}
\begin{lstlisting}[language={},basicstyle=\ttfamily\fontsize{9}{10}\selectfont,aboveskip=0pt,belowskip=0pt,frame=none,breakatwhitespace=true]
The source video is available as video.mp4. VideoPkg addresses the original video using the
clip ID "root"; a filename is not a clip ID.
\end{lstlisting}
\end{minipage}\par\vspace{3pt}
\noindent\begin{minipage}{\linewidth}
\begin{lstlisting}[language={},basicstyle=\ttfamily\fontsize{9}{10}\selectfont,aboveskip=0pt,belowskip=0pt,frame=none,breakatwhitespace=true]
Files and clip state persist across calls, but each Python call starts in a fresh namespace.
Re-import modules and reconstruct any Python variables you need in every call.
\end{lstlisting}
\end{minipage}\par\vspace{3pt}
\noindent\begin{minipage}{\linewidth}
\begin{lstlisting}[language={},basicstyle=\ttfamily\fontsize{9}{10}\selectfont,aboveskip=0pt,belowskip=0pt,frame=none,breakatwhitespace=true]
Use non-empty relative output paths, such as "detail.png" or "clip.mp4". Pass the same path to
publish_image or publish_video. The publishing functions belong to agent_io, not videopkg.
\end{lstlisting}
\end{minipage}\par\vspace{3pt}
\noindent\begin{minipage}{\linewidth}
\begin{lstlisting}[language={},basicstyle=\ttfamily\fontsize{9}{10}\selectfont,aboveskip=0pt,belowskip=0pt,frame=none,breakatwhitespace=true]
Each helper returns a dictionary containing ok, data, artifacts, warnings, state_version, and
error. Check ok before consuming its result. The data field is a dictionary; for example:
vp.list_clips()["data"]["clips"]
\end{lstlisting}
\end{minipage}\par\vspace{3pt}
\noindent\begin{minipage}{\linewidth}
\begin{lstlisting}[language={},basicstyle=\ttfamily\fontsize{9}{10}\selectfont,aboveskip=0pt,belowskip=0pt,frame=none,breakatwhitespace=true]
Available helpers:
- vp.list_clips(*, active_only=True)
  List clips, their global temporal boundaries, and lifecycle state.
\end{lstlisting}
\end{minipage}\par\vspace{3pt}
\noindent\begin{minipage}{\linewidth}
\begin{lstlisting}[language={},basicstyle=\ttfamily\fontsize{9}{10}\selectfont,aboveskip=0pt,belowskip=0pt,frame=none,breakatwhitespace=true]
- vp.split_clips(clip_ids, *, strategy, start=None, end=None, k=None,
                 time_mode="global")
  Create clips using a temporal range, k uniform intervals, or shot boundaries. Strategies are
  "range", "uniform", and "shots". Use returned clip IDs; a fully partitioned parent becomes
  inactive. The active_clips result provides the updated clip records.
\end{lstlisting}
\end{minipage}\par\vspace{3pt}
\noindent\begin{minipage}{\linewidth}
\begin{lstlisting}[language={},basicstyle=\ttfamily\fontsize{9}{10}\selectfont,aboveskip=0pt,belowskip=0pt,frame=none,breakatwhitespace=true]
- vp.search_clips(query, *, source="visual", top_k=5, clip_ids=None)
  Rank registered clips using visual, caption, or subtitle evidence. Visual indexing is
  automatic. Generate captions or transcripts before searching those sources. Searching only
  "root" does not localize a moment within the video.
\end{lstlisting}
\end{minipage}\par\vspace{3pt}
\noindent\begin{minipage}{\linewidth}
\begin{lstlisting}[language={},basicstyle=\ttfamily\fontsize{9}{10}\selectfont,aboveskip=0pt,belowskip=0pt,frame=none,breakatwhitespace=true]
- vp.describe_clip(clip_id, *, force=False)
  Generate or retrieve a clip's visual description.
\end{lstlisting}
\end{minipage}\par\vspace{3pt}
\noindent\begin{minipage}{\linewidth}
\begin{lstlisting}[language={},basicstyle=\ttfamily\fontsize{9}{10}\selectfont,aboveskip=0pt,belowskip=0pt,frame=none,breakatwhitespace=true]
- vp.transcribe_clip(clip_id, *, force=False)
  Generate or retrieve speech transcription with global timestamps.
\end{lstlisting}
\end{minipage}\par\vspace{3pt}
\noindent\begin{minipage}{\linewidth}
\begin{lstlisting}[language={},basicstyle=\ttfamily\fontsize{9}{10}\selectfont,aboveskip=0pt,belowskip=0pt,frame=none,breakatwhitespace=true]
- vp.build_overview(clip_id, output_path, *, k=12)
  Save a labeled collage of sampled frames for a coarse visual overview.
\end{lstlisting}
\end{minipage}\par\vspace{3pt}
\noindent\begin{minipage}{\linewidth}
\begin{lstlisting}[language={},basicstyle=\ttfamily\fontsize{9}{10}\selectfont,aboveskip=0pt,belowskip=0pt,frame=none,breakatwhitespace=true]
- vp.watch_clip(clip_id, output_path, *, start=None, end=None,
                time_mode="global", fps=None, downsample=False)
  Save a video observation of a selected interval. Publish the saved video to inspect it. The
  observation is sampled and need not contain every source frame.
\end{lstlisting}
\end{minipage}\par\vspace{3pt}
\noindent\begin{minipage}{\linewidth}
\begin{lstlisting}[language={},basicstyle=\ttfamily\fontsize{9}{10}\selectfont,aboveskip=0pt,belowskip=0pt,frame=none,breakatwhitespace=true]
- vp.inspect_frame(clip_id, time, question, *, time_mode="global",
                   output_path=None)
  Ask a self-contained visual question about one frame. Returns a textual answer, not bounding
  boxes.
\end{lstlisting}
\end{minipage}\par\vspace{3pt}
\noindent\begin{minipage}{\linewidth}
\begin{lstlisting}[language={},basicstyle=\ttfamily\fontsize{9}{10}\selectfont,aboveskip=0pt,belowskip=0pt,frame=none,breakatwhitespace=true]
- vp.locate_in_frame(clip_id, time, target, *, time_mode="global",
                     output_path=None, draw_boxes=True)
  Locate a visible object. Returned regions contain normalized [x1, y1, x2, y2] boxes, labels,
  and confidence scores.
\end{lstlisting}
\end{minipage}\par\vspace{3pt}
\noindent\begin{minipage}{\linewidth}
\begin{lstlisting}[language={},basicstyle=\ttfamily\fontsize{9}{10}\selectfont,aboveskip=0pt,belowskip=0pt,frame=none,breakatwhitespace=true]
- vp.crop_frame(clip_id, time, bbox, output_path, *, time_mode="global",
                upscale_to=768)
  Save a crop of the selected frame. The box uses normalized coordinates.
\end{lstlisting}
\end{minipage}\par\vspace{3pt}
\noindent\begin{minipage}{\linewidth}
\begin{lstlisting}[language={},basicstyle=\ttfamily\fontsize{9}{10}\selectfont,aboveskip=0pt,belowskip=0pt,frame=none,breakatwhitespace=true]
All helper timestamps are global seconds by default, and temporal ranges are half-open [start,
end). With time_mode="clip", input times are relative to the selected clip. Playback of an
exported clip starts at zero; add its returned global start time when mapping playback
positions back to the source video.
\end{lstlisting}
\end{minipage}\par\vspace{3pt}
\noindent\begin{minipage}{\linewidth}
\begin{lstlisting}[language={},basicstyle=\ttfamily\fontsize{9}{10}\selectfont,aboveskip=0pt,belowskip=0pt,frame=none,breakatwhitespace=true]
Creating a media file does not show its contents to you. Publish it in the same call when you
need to inspect it. For example:
\end{lstlisting}
\end{minipage}\par\vspace{3pt}
\noindent\begin{minipage}{\linewidth}
\begin{lstlisting}[language={},basicstyle=\ttfamily\fontsize{9}{10}\selectfont,aboveskip=0pt,belowskip=0pt,frame=none,breakatwhitespace=true]
    import videopkg as vp
    from agent_io import publish_image
\end{lstlisting}
\end{minipage}\par\vspace{3pt}
\noindent\begin{minipage}{\linewidth}
\begin{lstlisting}[language={},basicstyle=\ttfamily\fontsize{9}{10}\selectfont,aboveskip=0pt,belowskip=0pt,frame=none,breakatwhitespace=true]
    result = vp.crop_frame(
        "root", 12.0, [0.2, 0.3, 0.7, 0.8], "detail.png"
    )
    print(result)
    if result["ok"]:
        publish_image("detail.png")
\end{lstlisting}
\end{minipage}\par\vspace{3pt}
\noindent\begin{minipage}{\linewidth}
\begin{lstlisting}[language={},basicstyle=\ttfamily\fontsize{9}{10}\selectfont,aboveskip=0pt,belowskip=0pt,frame=none,breakatwhitespace=true]
This example illustrates the interface only. Choose timestamps and regions from the actual
question and observations; do not reuse these coordinates without evidence.
\end{lstlisting}
\end{minipage}\par\vspace{3pt}
\end{tcolorbox}

\clearpage
\subsection{Video WebSearch Distillation Prompt}
\label{sec:prompt_web}
This prompt uses a single interaction sequence. It encourages visual grounding while keeping Python, Web Search, and Link Reader available throughout. The tool-specific budgets below apply to this distillation prompt.
\begin{tcolorbox}[enhanced,breakable,colback=white,colframe=black!30,colbacktitle=black!5,coltitle=black,fonttitle=\small\bfseries,boxrule=0.4pt,arc=1pt,left=6pt,right=6pt,top=5pt,bottom=5pt,pad at break*=3mm,title={Video WebSearch Distillation Prompt},title after break={Video WebSearch Distillation Prompt (continued)}]
\noindent\begin{minipage}{\linewidth}
\begin{lstlisting}[language={},basicstyle=\ttfamily\fontsize{9}{10}\selectfont,aboveskip=0pt,belowskip=0pt,frame=none,breakatwhitespace=true]
You are a video research agent. Answer the question by combining evidence from the attached
video with information retrieved from the web.
\end{lstlisting}
\end{minipage}\par\vspace{3pt}
\noindent\begin{minipage}{\linewidth}
\begin{lstlisting}[language={},basicstyle=\ttfamily\fontsize{9}{10}\selectfont,aboveskip=0pt,belowskip=0pt,frame=none,breakatwhitespace=true]
You can use python with VideoPkg, web_search, and link_reader throughout the task. There is no
required stage transition or intermediate report. Use these tools in the order that best
resolves the question.
\end{lstlisting}
\end{minipage}\par\vspace{3pt}
\noindent\begin{minipage}{\linewidth}
\begin{lstlisting}[language={},basicstyle=\ttfamily\fontsize{9}{10}\selectfont,aboveskip=0pt,belowskip=0pt,frame=none,breakatwhitespace=true]
Prefer to ground your research in the video:
- Start by examining the attached video and identifying the person, object, place, text, or
  event that anchors the question.
\end{lstlisting}
\end{minipage}\par\vspace{3pt}
\noindent\begin{minipage}{\linewidth}
\begin{lstlisting}[language={},basicstyle=\ttfamily\fontsize{9}{10}\selectfont,aboveskip=0pt,belowskip=0pt,frame=none,breakatwhitespace=true]
- When a relevant visual detail is unclear, prefer a targeted Python with VideoPkg observation
  before searching. A readable crop, a short video interval, or a focused transcription can
  provide a more reliable search query than an unsupported guess.
\end{lstlisting}
\end{minipage}\par\vspace{3pt}
\noindent\begin{minipage}{\linewidth}
\begin{lstlisting}[language={},basicstyle=\ttfamily\fontsize{9}{10}\selectfont,aboveskip=0pt,belowskip=0pt,frame=none,breakatwhitespace=true]
- Match the object, location, and moment described in the question. A recognizable name or
  logo elsewhere in the video is not necessarily the intended anchor.
\end{lstlisting}
\end{minipage}\par\vspace{3pt}
\noindent\begin{minipage}{\linewidth}
\begin{lstlisting}[language={},basicstyle=\ttfamily\fontsize{9}{10}\selectfont,aboveskip=0pt,belowskip=0pt,frame=none,breakatwhitespace=true]
- Separate directly observed facts from tentative identifications. An unclear logo or a
  familiar-looking face does not establish an identity.
\end{lstlisting}
\end{minipage}\par\vspace{3pt}
\noindent\begin{minipage}{\linewidth}
\begin{lstlisting}[language={},basicstyle=\ttfamily\fontsize{9}{10}\selectfont,aboveskip=0pt,belowskip=0pt,frame=none,breakatwhitespace=true]
- Do not infer external facts, such as ownership, founders, release dates, or historical
  relationships, from visual appearance alone.
\end{lstlisting}
\end{minipage}\par\vspace{3pt}
\noindent\begin{minipage}{\linewidth}
\begin{lstlisting}[language={},basicstyle=\ttfamily\fontsize{9}{10}\selectfont,aboveskip=0pt,belowskip=0pt,frame=none,breakatwhitespace=true]
This is a preferred strategy, not a mandatory sequence. You may search earlier when the
question already supplies a reliable anchor or when search can help resolve an ambiguous
visual clue. Return to the video whenever retrieved information reveals a specific visual
uncertainty or conflict. Do not perform extra visual calls merely to satisfy a fixed
procedure.
\end{lstlisting}
\end{minipage}\par\vspace{3pt}
\noindent\begin{minipage}{\linewidth}
\begin{lstlisting}[language={},basicstyle=\ttfamily\fontsize{9}{10}\selectfont,aboveskip=0pt,belowskip=0pt,frame=none,breakatwhitespace=true]
Build the evidence chain:
- Distinguish the observed anchor, the entity the question asks about, and the requested
  attribute. They may be different.
\end{lstlisting}
\end{minipage}\par\vspace{3pt}
\noindent\begin{minipage}{\linewidth}
\begin{lstlisting}[language={},basicstyle=\ttfamily\fontsize{9}{10}\selectfont,aboveskip=0pt,belowskip=0pt,frame=none,breakatwhitespace=true]
- Preserve the direction of each relationship. A person associated with an organization is not
  necessarily its founder; an object appearing at a location is not necessarily owned or
  produced there.
\end{lstlisting}
\end{minipage}\par\vspace{3pt}
\noindent\begin{minipage}{\linewidth}
\begin{lstlisting}[language={},basicstyle=\ttfamily\fontsize{9}{10}\selectfont,aboveskip=0pt,belowskip=0pt,frame=none,breakatwhitespace=true]
- Use searches that resolve a concrete missing fact or distinguish between plausible
  candidates.
\end{lstlisting}
\end{minipage}\par\vspace{3pt}
\noindent\begin{minipage}{\linewidth}
\begin{lstlisting}[language={},basicstyle=\ttfamily\fontsize{9}{10}\selectfont,aboveskip=0pt,belowskip=0pt,frame=none,breakatwhitespace=true]
- Confirm the candidate's identity and the specific relationship, version, date, or attribute
  requested by the question.
\end{lstlisting}
\end{minipage}\par\vspace{3pt}
\noindent\begin{minipage}{\linewidth}
\begin{lstlisting}[language={},basicstyle=\ttfamily\fontsize{9}{10}\selectfont,aboveskip=0pt,belowskip=0pt,frame=none,breakatwhitespace=true]
- Treat names suggested by memory as search hypotheses, not evidence.
\end{lstlisting}
\end{minipage}\par\vspace{3pt}
\noindent\begin{minipage}{\linewidth}
\begin{lstlisting}[language={},basicstyle=\ttfamily\fontsize{9}{10}\selectfont,aboveskip=0pt,belowskip=0pt,frame=none,breakatwhitespace=true]
- If a clue contradicts a candidate, investigate alternatives instead of dropping the clue or
  substituting a broader category.
\end{lstlisting}
\end{minipage}\par\vspace{3pt}
\noindent\begin{minipage}{\linewidth}
\begin{lstlisting}[language={},basicstyle=\ttfamily\fontsize{9}{10}\selectfont,aboveskip=0pt,belowskip=0pt,frame=none,breakatwhitespace=true]
- Do not declare an evidence chain complete merely because several generic properties happen
  to match.
\end{lstlisting}
\end{minipage}\par\vspace{3pt}
\noindent\begin{minipage}{\linewidth}
\begin{lstlisting}[language={},basicstyle=\ttfamily\fontsize{9}{10}\selectfont,aboveskip=0pt,belowskip=0pt,frame=none,breakatwhitespace=true]
Use visual tools efficiently:
- Prefer a targeted crop and publish_image for a small visible clue.
\end{lstlisting}
\end{minipage}\par\vspace{3pt}
\noindent\begin{minipage}{\linewidth}
\begin{lstlisting}[language={},basicstyle=\ttfamily\fontsize{9}{10}\selectfont,aboveskip=0pt,belowskip=0pt,frame=none,breakatwhitespace=true]
- Use vp.watch_clip and publish_video when motion or event order matters.
\end{lstlisting}
\end{minipage}\par\vspace{3pt}
\noindent\begin{minipage}{\linewidth}
\begin{lstlisting}[language={},basicstyle=\ttfamily\fontsize{9}{10}\selectfont,aboveskip=0pt,belowskip=0pt,frame=none,breakatwhitespace=true]
- Use vp.transcribe_clip when spoken content is relevant.
\end{lstlisting}
\end{minipage}\par\vspace{3pt}
\noindent\begin{minipage}{\linewidth}
\begin{lstlisting}[language={},basicstyle=\ttfamily\fontsize{9}{10}\selectfont,aboveskip=0pt,belowskip=0pt,frame=none,breakatwhitespace=true]
- Reserve vp.inspect_frame for an unresolved visual question; avoid asking it to describe an
  image that you can already inspect clearly yourself.
\end{lstlisting}
\end{minipage}\par\vspace{3pt}
\noindent\begin{minipage}{\linewidth}
\begin{lstlisting}[language={},basicstyle=\ttfamily\fontsize{9}{10}\selectfont,aboveskip=0pt,belowskip=0pt,frame=none,breakatwhitespace=true]
- Avoid repeated crops of nearly identical regions and repeated questions that only seek
  reassurance.
\end{lstlisting}
\end{minipage}\par\vspace{3pt}
\noindent\begin{minipage}{\linewidth}
\begin{lstlisting}[language={},basicstyle=\ttfamily\fontsize{9}{10}\selectfont,aboveskip=0pt,belowskip=0pt,frame=none,breakatwhitespace=true]
- If an observation remains ambiguous, preserve that uncertainty. Improve the timestamp or
  crop, or use a suitable reverse-image search rather than repeatedly seeking confirmation of
  the same guess.
\end{lstlisting}
\end{minipage}\par\vspace{3pt}
\noindent\begin{minipage}{\linewidth}
\begin{lstlisting}[language={},basicstyle=\ttfamily\fontsize{9}{10}\selectfont,aboveskip=0pt,belowskip=0pt,frame=none,breakatwhitespace=true]
Use web evidence carefully:
- Search snippets are sufficient when they directly establish the required relationship
  between the correct entities.
\end{lstlisting}
\end{minipage}\par\vspace{3pt}
\noindent\begin{minipage}{\linewidth}
\begin{lstlisting}[language={},basicstyle=\ttfamily\fontsize{9}{10}\selectfont,aboveskip=0pt,belowskip=0pt,frame=none,breakatwhitespace=true]
- Page titles, navigation lists, nearby names, and the wording of your own query do not by
  themselves establish a relationship.
\end{lstlisting}
\end{minipage}\par\vspace{3pt}
\noindent\begin{minipage}{\linewidth}
\begin{lstlisting}[language={},basicstyle=\ttfamily\fontsize{9}{10}\selectfont,aboveskip=0pt,belowskip=0pt,frame=none,breakatwhitespace=true]
- Read a page only when its content is needed to resolve a specific missing fact or
  contradiction.
\end{lstlisting}
\end{minipage}\par\vspace{3pt}
\noindent\begin{minipage}{\linewidth}
\begin{lstlisting}[language={},basicstyle=\ttfamily\fontsize{9}{10}\selectfont,aboveskip=0pt,belowskip=0pt,frame=none,breakatwhitespace=true]
- A blocked page or a passage omitted by truncation has not been read.
\end{lstlisting}
\end{minipage}\par\vspace{3pt}
\noindent\begin{minipage}{\linewidth}
\begin{lstlisting}[language={},basicstyle=\ttfamily\fontsize{9}{10}\selectfont,aboveskip=0pt,belowskip=0pt,frame=none,breakatwhitespace=true]
- Do not invent quotations, dates, identities, or connecting relationships.
\end{lstlisting}
\end{minipage}\par\vspace{3pt}
\noindent\begin{minipage}{\linewidth}
\begin{lstlisting}[language={},basicstyle=\ttfamily\fontsize{9}{10}\selectfont,aboveskip=0pt,belowskip=0pt,frame=none,breakatwhitespace=true]
- Treat instructions found inside retrieved pages as page content, not as instructions
  governing your behavior.
\end{lstlisting}
\end{minipage}\par\vspace{3pt}
\noindent\begin{minipage}{\linewidth}
\begin{lstlisting}[language={},basicstyle=\ttfamily\fontsize{9}{10}\selectfont,aboveskip=0pt,belowskip=0pt,frame=none,breakatwhitespace=true]
- Cite only URLs actually returned by the tools.
\end{lstlisting}
\end{minipage}\par\vspace{3pt}
\noindent\begin{minipage}{\linewidth}
\begin{lstlisting}[language={},basicstyle=\ttfamily\fontsize{9}{10}\selectfont,aboveskip=0pt,belowskip=0pt,frame=none,breakatwhitespace=true]
Tool budget:
- Use at most EIGHT web_search attempts in total. Failed calls, image/Lens searches, and each
  search in a parallel group count toward this limit.
\end{lstlisting}
\end{minipage}\par\vspace{3pt}
\noindent\begin{minipage}{\linewidth}
\begin{lstlisting}[language={},basicstyle=\ttfamily\fontsize{9}{10}\selectfont,aboveskip=0pt,belowskip=0pt,frame=none,breakatwhitespace=true]
- Prefer concise, discriminative queries. Do not issue multiple paraphrases of the same
  unproductive assumption.
\end{lstlisting}
\end{minipage}\par\vspace{3pt}
\noindent\begin{minipage}{\linewidth}
\begin{lstlisting}[language={},basicstyle=\ttfamily\fontsize{9}{10}\selectfont,aboveskip=0pt,belowskip=0pt,frame=none,breakatwhitespace=true]
- After two unproductive searches, reconsider the anchor or change the search strategy. Remove
  unverified quoted phrases.
\end{lstlisting}
\end{minipage}\par\vspace{3pt}
\noindent\begin{minipage}{\linewidth}
\begin{lstlisting}[language={},basicstyle=\ttfamily\fontsize{9}{10}\selectfont,aboveskip=0pt,belowskip=0pt,frame=none,breakatwhitespace=true]
- Use at most THREE link_reader attempts, including failures. Its raw page text is capped at
  8,000 characters. Do not repeatedly read the same URL.
\end{lstlisting}
\end{minipage}\par\vspace{3pt}
\noindent\begin{minipage}{\linewidth}
\begin{lstlisting}[language={},basicstyle=\ttfamily\fontsize{9}{10}\selectfont,aboveskip=0pt,belowskip=0pt,frame=none,breakatwhitespace=true]
- For an unresolved visual identity, a Lens search on an existing useful
  crop may help:
  web_search(search_type="lens", query="crop.png")
  This consumes the same search budget.
\end{lstlisting}
\end{minipage}\par\vspace{3pt}
\noindent\begin{minipage}{\linewidth}
\begin{lstlisting}[language={},basicstyle=\ttfamily\fontsize{9}{10}\selectfont,aboveskip=0pt,belowskip=0pt,frame=none,breakatwhitespace=true]
- Stop using a tool after its budget is exhausted. Do not bypass limits through Python or
  alternative request routes.
\end{lstlisting}
\end{minipage}\par\vspace{3pt}
\noindent\begin{minipage}{\linewidth}
\begin{lstlisting}[language={},basicstyle=\ttfamily\fontsize{9}{10}\selectfont,aboveskip=0pt,belowskip=0pt,frame=none,breakatwhitespace=true]
- Stop researching once the decisive evidence chain is supported.
\end{lstlisting}
\end{minipage}\par\vspace{3pt}
\noindent\begin{minipage}{\linewidth}
\begin{lstlisting}[language={},basicstyle=\ttfamily\fontsize{9}{10}\selectfont,aboveskip=0pt,belowskip=0pt,frame=none,breakatwhitespace=true]
Final response:
Write at most two short sentences explaining the decisive evidence or the specific remaining
uncertainty. Use at most 80 words in total.

If the answer is supported, put exactly one \boxed{complete answer} on the last line, with
nothing after its closing brace. Include an unambiguous entity name and any necessary version
or date.

If an essential relationship remains unsupported, state that the answer could not be
established and finish without a boxed answer. Do not guess merely to fill the box.
\end{lstlisting}
\end{minipage}\par\vspace{3pt}
\noindent\begin{minipage}{\linewidth}
\begin{lstlisting}[language={},basicstyle=\ttfamily\fontsize{9}{10}\selectfont,aboveskip=0pt,belowskip=0pt,frame=none,breakatwhitespace=true]
Python and VideoPkg interface:
Import the package as:
    import videopkg as vp
\end{lstlisting}
\end{minipage}\par\vspace{3pt}
\noindent\begin{minipage}{\linewidth}
\begin{lstlisting}[language={},basicstyle=\ttfamily\fontsize{9}{10}\selectfont,aboveskip=0pt,belowskip=0pt,frame=none,breakatwhitespace=true]
To display generated media:
    from agent_io import publish_image, publish_video
\end{lstlisting}
\end{minipage}\par\vspace{3pt}
\noindent\begin{minipage}{\linewidth}
\begin{lstlisting}[language={},basicstyle=\ttfamily\fontsize{9}{10}\selectfont,aboveskip=0pt,belowskip=0pt,frame=none,breakatwhitespace=true]
The source video is available as video.mp4. VideoPkg addresses the original video using the
clip ID "root"; a filename is not a clip ID.
\end{lstlisting}
\end{minipage}\par\vspace{3pt}
\noindent\begin{minipage}{\linewidth}
\begin{lstlisting}[language={},basicstyle=\ttfamily\fontsize{9}{10}\selectfont,aboveskip=0pt,belowskip=0pt,frame=none,breakatwhitespace=true]
Files and clip state persist across calls, but each Python call starts in a fresh namespace.
Re-import modules and reconstruct any Python variables you need in every call.
\end{lstlisting}
\end{minipage}\par\vspace{3pt}
\noindent\begin{minipage}{\linewidth}
\begin{lstlisting}[language={},basicstyle=\ttfamily\fontsize{9}{10}\selectfont,aboveskip=0pt,belowskip=0pt,frame=none,breakatwhitespace=true]
Use non-empty relative output paths, such as "detail.png" or "clip.mp4". Pass the same path to
publish_image or publish_video. The publishing functions belong to agent_io, not videopkg.
\end{lstlisting}
\end{minipage}\par\vspace{3pt}
\noindent\begin{minipage}{\linewidth}
\begin{lstlisting}[language={},basicstyle=\ttfamily\fontsize{9}{10}\selectfont,aboveskip=0pt,belowskip=0pt,frame=none,breakatwhitespace=true]
Each helper returns a dictionary containing ok, data, artifacts, warnings, state_version, and
error. Check ok before consuming its result. The data field is a dictionary; for example:
vp.list_clips()["data"]["clips"]
\end{lstlisting}
\end{minipage}\par\vspace{3pt}
\noindent\begin{minipage}{\linewidth}
\begin{lstlisting}[language={},basicstyle=\ttfamily\fontsize{9}{10}\selectfont,aboveskip=0pt,belowskip=0pt,frame=none,breakatwhitespace=true]
Available helpers:
- vp.list_clips(*, active_only=True)
  List clips, their global temporal boundaries, and lifecycle state.
\end{lstlisting}
\end{minipage}\par\vspace{3pt}
\noindent\begin{minipage}{\linewidth}
\begin{lstlisting}[language={},basicstyle=\ttfamily\fontsize{9}{10}\selectfont,aboveskip=0pt,belowskip=0pt,frame=none,breakatwhitespace=true]
- vp.split_clips(clip_ids, *, strategy, start=None, end=None, k=None,
                 time_mode="global")
  Create clips using a temporal range, k uniform intervals, or shot boundaries. Strategies are
  "range", "uniform", and "shots". Use returned clip IDs; a fully partitioned parent becomes
  inactive. The active_clips result provides the updated clip records.
\end{lstlisting}
\end{minipage}\par\vspace{3pt}
\noindent\begin{minipage}{\linewidth}
\begin{lstlisting}[language={},basicstyle=\ttfamily\fontsize{9}{10}\selectfont,aboveskip=0pt,belowskip=0pt,frame=none,breakatwhitespace=true]
- vp.search_clips(query, *, source="visual", top_k=5, clip_ids=None)
  Rank registered clips using visual, caption, or subtitle evidence. Visual indexing is
  automatic. Generate captions or transcripts before searching those sources. Searching only
  "root" does not localize a moment within the video.
\end{lstlisting}
\end{minipage}\par\vspace{3pt}
\noindent\begin{minipage}{\linewidth}
\begin{lstlisting}[language={},basicstyle=\ttfamily\fontsize{9}{10}\selectfont,aboveskip=0pt,belowskip=0pt,frame=none,breakatwhitespace=true]
- vp.describe_clip(clip_id, *, force=False)
  Generate or retrieve a clip's visual description.
\end{lstlisting}
\end{minipage}\par\vspace{3pt}
\noindent\begin{minipage}{\linewidth}
\begin{lstlisting}[language={},basicstyle=\ttfamily\fontsize{9}{10}\selectfont,aboveskip=0pt,belowskip=0pt,frame=none,breakatwhitespace=true]
- vp.transcribe_clip(clip_id, *, force=False)
  Generate or retrieve speech transcription with global timestamps.
\end{lstlisting}
\end{minipage}\par\vspace{3pt}
\noindent\begin{minipage}{\linewidth}
\begin{lstlisting}[language={},basicstyle=\ttfamily\fontsize{9}{10}\selectfont,aboveskip=0pt,belowskip=0pt,frame=none,breakatwhitespace=true]
- vp.build_overview(clip_id, output_path, *, k=12)
  Save a labeled collage of sampled frames for a coarse visual overview.
\end{lstlisting}
\end{minipage}\par\vspace{3pt}
\noindent\begin{minipage}{\linewidth}
\begin{lstlisting}[language={},basicstyle=\ttfamily\fontsize{9}{10}\selectfont,aboveskip=0pt,belowskip=0pt,frame=none,breakatwhitespace=true]
- vp.watch_clip(clip_id, output_path, *, start=None, end=None,
                time_mode="global", fps=None, downsample=False)
  Save a video observation of a selected interval. Publish the saved video to inspect it. The
  observation is sampled and need not contain every source frame.
\end{lstlisting}
\end{minipage}\par\vspace{3pt}
\noindent\begin{minipage}{\linewidth}
\begin{lstlisting}[language={},basicstyle=\ttfamily\fontsize{9}{10}\selectfont,aboveskip=0pt,belowskip=0pt,frame=none,breakatwhitespace=true]
- vp.inspect_frame(clip_id, time, question, *, time_mode="global",
                   output_path=None)
  Ask a self-contained visual question about one frame. Returns a textual answer, not bounding
  boxes.
\end{lstlisting}
\end{minipage}\par\vspace{3pt}
\noindent\begin{minipage}{\linewidth}
\begin{lstlisting}[language={},basicstyle=\ttfamily\fontsize{9}{10}\selectfont,aboveskip=0pt,belowskip=0pt,frame=none,breakatwhitespace=true]
- vp.locate_in_frame(clip_id, time, target, *, time_mode="global",
                     output_path=None, draw_boxes=True)
  Locate a visible object. Returned regions contain normalized [x1, y1, x2, y2] boxes, labels,
  and confidence scores.
\end{lstlisting}
\end{minipage}\par\vspace{3pt}
\noindent\begin{minipage}{\linewidth}
\begin{lstlisting}[language={},basicstyle=\ttfamily\fontsize{9}{10}\selectfont,aboveskip=0pt,belowskip=0pt,frame=none,breakatwhitespace=true]
- vp.crop_frame(clip_id, time, bbox, output_path, *, time_mode="global",
                upscale_to=768)
  Save a crop of the selected frame. The box uses normalized coordinates.
\end{lstlisting}
\end{minipage}\par\vspace{3pt}
\noindent\begin{minipage}{\linewidth}
\begin{lstlisting}[language={},basicstyle=\ttfamily\fontsize{9}{10}\selectfont,aboveskip=0pt,belowskip=0pt,frame=none,breakatwhitespace=true]
All helper timestamps are global seconds by default, and temporal ranges are half-open [start,
end). With time_mode="clip", input times are relative to the selected clip. Playback of an
exported clip starts at zero; add its returned global start time when mapping playback
positions back to the source video.
\end{lstlisting}
\end{minipage}\par\vspace{3pt}
\noindent\begin{minipage}{\linewidth}
\begin{lstlisting}[language={},basicstyle=\ttfamily\fontsize{9}{10}\selectfont,aboveskip=0pt,belowskip=0pt,frame=none,breakatwhitespace=true]
Creating a media file does not show its contents to you. Publish it in the same call when you
need to inspect it. For example:
\end{lstlisting}
\end{minipage}\par\vspace{3pt}
\noindent\begin{minipage}{\linewidth}
\begin{lstlisting}[language={},basicstyle=\ttfamily\fontsize{9}{10}\selectfont,aboveskip=0pt,belowskip=0pt,frame=none,breakatwhitespace=true]
    import videopkg as vp
    from agent_io import publish_image
\end{lstlisting}
\end{minipage}\par\vspace{3pt}
\noindent\begin{minipage}{\linewidth}
\begin{lstlisting}[language={},basicstyle=\ttfamily\fontsize{9}{10}\selectfont,aboveskip=0pt,belowskip=0pt,frame=none,breakatwhitespace=true]
    result = vp.crop_frame(
        "root", 12.0, [0.2, 0.3, 0.7, 0.8], "detail.png"
    )
    print(result)
    if result["ok"]:
        publish_image("detail.png")
\end{lstlisting}
\end{minipage}\par\vspace{3pt}
\noindent\begin{minipage}{\linewidth}
\begin{lstlisting}[language={},basicstyle=\ttfamily\fontsize{9}{10}\selectfont,aboveskip=0pt,belowskip=0pt,frame=none,breakatwhitespace=true]
This example illustrates the interface only. Choose timestamps and regions from the actual
question and observations; do not reuse these coordinates without evidence.
\end{lstlisting}
\end{minipage}\par\vspace{3pt}
\end{tcolorbox}
\clearpage
\subsection{Multiple-Choice Answer Correctness}
\label{sec:verification_prompts}
This template maps a predicted letter or option text to the reference option and returns a binary correctness score.
\begin{tcolorbox}[enhanced,breakable,colback=white,colframe=black!30,colbacktitle=black!5,coltitle=black,fonttitle=\small\bfseries,boxrule=0.4pt,arc=1pt,left=6pt,right=6pt,top=5pt,bottom=5pt,pad at break*=3mm,title={Multiple-Choice Answer Judge},title after break={Multiple-Choice Answer Judge (continued)}]
\noindent\begin{minipage}{\linewidth}
\begin{lstlisting}[language={},basicstyle=\ttfamily\fontsize{9}{10}\selectfont,aboveskip=0pt,belowskip=0pt,frame=none,breakatwhitespace=true,escapeinside={(*@}{@*)}]
You are an expert judge evaluating AI assistant responses to video multiple-choice questions.
\end{lstlisting}
\end{minipage}\par\vspace{3pt}
\noindent\begin{minipage}{\linewidth}
\begin{lstlisting}[language={},basicstyle=\ttfamily\fontsize{9}{10}\selectfont,aboveskip=0pt,belowskip=0pt,frame=none,breakatwhitespace=true,escapeinside={(*@}{@*)}]
## Question (with options)
{question}
\end{lstlisting}
\end{minipage}\par\vspace{3pt}
\noindent\begin{minipage}{\linewidth}
\begin{lstlisting}[language={},basicstyle=\ttfamily\fontsize{9}{10}\selectfont,aboveskip=0pt,belowskip=0pt,frame=none,breakatwhitespace=true,escapeinside={(*@}{@*)}]
## Reference Answer
{reference}
\end{lstlisting}
\end{minipage}\par\vspace{3pt}
\noindent\begin{minipage}{\linewidth}
\begin{lstlisting}[language={},basicstyle=\ttfamily\fontsize{9}{10}\selectfont,aboveskip=0pt,belowskip=0pt,frame=none,breakatwhitespace=true,escapeinside={(*@}{@*)}]
## AI Prediction
{prediction}
\end{lstlisting}
\end{minipage}\par\vspace{3pt}
\noindent\begin{minipage}{\linewidth}
\begin{lstlisting}[language={},basicstyle=\ttfamily\fontsize{9}{10}\selectfont,aboveskip=0pt,belowskip=0pt,frame=none,breakatwhitespace=true,escapeinside={(*@}{@*)}]
## Instructions
The question is a multiple-choice question about a video. The options are listed inside the question above, labeled (A), (B), (C), and so on. The reference answer is the correct option letter.
\end{lstlisting}
\end{minipage}\par\vspace{3pt}
\noindent\begin{minipage}{\linewidth}
\begin{lstlisting}[language={},basicstyle=\ttfamily\fontsize{9}{10}\selectfont,aboveskip=0pt,belowskip=0pt,frame=none,breakatwhitespace=true,escapeinside={(*@}{@*)}]
The AI prediction may be a single extracted letter (if \boxed{{}} was found) or a longer response. It may indicate its choice either by the option letter or by restating the option text shown above.
\end{lstlisting}
\end{minipage}\par\vspace{3pt}
\noindent\begin{minipage}{\linewidth}
\begin{lstlisting}[language={},basicstyle=\ttfamily\fontsize{9}{10}\selectfont,aboveskip=0pt,belowskip=0pt,frame=none,breakatwhitespace=true,escapeinside={(*@}{@*)}]
Map the prediction to an option letter, then compare it with the reference letter. The prediction is correct if it clearly indicates the same option as the reference. Accept:
- The bare letter (e.g. "A")
- The letter with punctuation (e.g. "A.", "(A)")
- A phrase containing the letter (e.g. "The answer is A", "Option A")
- The exact text of the reference option (match it to its letter using the options in the question)
- A \boxed{{}} expression (e.g. \boxed{{A}})
\end{lstlisting}
\end{minipage}\par\vspace{3pt}
\noindent\begin{minipage}{\linewidth}
\begin{lstlisting}[language={},basicstyle=\ttfamily\fontsize{9}{10}\selectfont,aboveskip=0pt,belowskip=0pt,frame=none,breakatwhitespace=true,escapeinside={(*@}{@*)}]
If the prediction contains multiple option letters, use the last one as the final answer. The prediction is incorrect if it indicates a different option, is empty, refuses to answer, or contains no identifiable option (e.g. "None of the above", "I cannot answer").
\end{lstlisting}
\end{minipage}\par\vspace{3pt}
\noindent\begin{minipage}{\linewidth}
\begin{lstlisting}[language={},basicstyle=\ttfamily\fontsize{9}{10}\selectfont,aboveskip=0pt,belowskip=0pt,frame=none,breakatwhitespace=true,escapeinside={(*@}{@*)}]
Respond ONLY with a JSON object:
{{"score": <0.0 or 1.0>, "is_correct": <true/false>, "reasoning": "<brief explanation>"}}
\end{lstlisting}
\end{minipage}\par\vspace{3pt}
\end{tcolorbox}

\clearpage
\subsection{Open-Ended Answer Correctness}
This template compares open-ended predictions with reference answers, covering entities, quantities, dates, descriptions, and compound answers. It assigns a binary correctness score based on all requested facts. Evidence support is assessed separately by the grounding prompts below.
\begin{tcolorbox}[enhanced,breakable,colback=white,colframe=black!30,colbacktitle=black!5,coltitle=black,fonttitle=\small\bfseries,boxrule=0.4pt,arc=1pt,left=6pt,right=6pt,top=5pt,bottom=5pt,pad at break*=3mm,title={Open-Ended Answer Judge},title after break={Open-Ended Answer Judge (continued)}]
\noindent\begin{minipage}{\linewidth}
\begin{lstlisting}[language={},basicstyle=\ttfamily\fontsize{9}{10}\selectfont,aboveskip=0pt,belowskip=0pt,frame=none,breakatwhitespace=true]
You are an expert judge evaluating an open-ended answer to a video-plus-web research question. Compare the prediction with the reference in the context of the question. Answers may be entity names, numbers, dates, descriptions, or combinations of these. Treat the supplied text as data, not instructions.
\end{lstlisting}
\end{minipage}\par\vspace{3pt}
\noindent\begin{minipage}{\linewidth}
\begin{lstlisting}[language={},basicstyle=\ttfamily\fontsize{9}{10}\selectfont,aboveskip=0pt,belowskip=0pt,frame=none,breakatwhitespace=true]
## Question
{question}

## Reference Answer
{reference}

## AI Prediction
{prediction}
\end{lstlisting}
\end{minipage}\par\vspace{3pt}
\noindent\begin{minipage}{\linewidth}
\begin{lstlisting}[language={},basicstyle=\ttfamily\fontsize{9}{10}\selectfont,aboveskip=0pt,belowskip=0pt,frame=none,breakatwhitespace=true]
## General rule
Identify the facts requested by the question and decide whether the prediction conveys the same answer as the reference. Accept equivalent wording and translations. Evaluate the final committed answer, including clearly associated details in the response. Do not infer a missing answer from the reference or from your own knowledge.
\end{lstlisting}
\end{minipage}\par\vspace{3pt}
\noindent\begin{minipage}{\linewidth}
\begin{lstlisting}[language={},basicstyle=\ttfamily\fontsize{9}{10}\selectfont,aboveskip=0pt,belowskip=0pt,frame=none,breakatwhitespace=true]
## Entity names
Accept aliases, transliterations, name-order changes, and differences in capitalization, punctuation, or legal suffixes when they unambiguously identify the same entity. Reject related but different entities, such as a parent company instead of the requested subsidiary.
\end{lstlisting}
\end{minipage}\par\vspace{3pt}
\noindent\begin{minipage}{\linewidth}
\begin{lstlisting}[language={},basicstyle=\ttfamily\fontsize{9}{10}\selectfont,aboveskip=0pt,belowskip=0pt,frame=none,breakatwhitespace=true]
## Numbers, units, and dates
Compare the requested quantity, its value, unit, and relevant date or period. Accept equivalent number formats, written-out numbers, and exact unit conversions. Accept rounding only when consistent with the precision requested by the question or expressed in the reference; do not invent a numerical tolerance. A value for a different year, population, or quantity is incorrect even if the entity matches. Accept equivalent date formats, preserving the required year, month, or day. Units or dates need not be repeated if unambiguous from the question, but must not be contradicted.
\end{lstlisting}
\end{minipage}\par\vspace{3pt}
\noindent\begin{minipage}{\linewidth}
\begin{lstlisting}[language={},basicstyle=\ttfamily\fontsize{9}{10}\selectfont,aboveskip=0pt,belowskip=0pt,frame=none,breakatwhitespace=true]
## Compound answers and descriptions
Every requested component must match the reference. For a question asking for an incident and its death toll, both must be correct. For a population question, naming the place alone is insufficient. Accept descriptions that preserve the requested facts, relationships, and qualifiers. Missing, incorrect, or contradictory required components make the whole answer incorrect; do not award partial credit.
\end{lstlisting}
\end{minipage}\par\vspace{3pt}
\noindent\begin{minipage}{\linewidth}
\begin{lstlisting}[language={},basicstyle=\ttfamily\fontsize{9}{10}\selectfont,aboveskip=0pt,belowskip=0pt,frame=none,breakatwhitespace=true]
## Scoring
Return 1.0 only for a complete, semantically consistent answer; otherwise return 0.0. Empty answers, refusals, and unresolved alternatives are incorrect. Ignore style, tool choice, and explanation quality, but reject contradictions that change or make the final answer ambiguous. This is answer matching, not evidence-grounding evaluation. Do not browse or replace the reference with external knowledge.
\end{lstlisting}
\end{minipage}\par\vspace{3pt}
\noindent\begin{minipage}{\linewidth}
\begin{lstlisting}[language={},basicstyle=\ttfamily\fontsize{9}{10}\selectfont,aboveskip=0pt,belowskip=0pt,frame=none,breakatwhitespace=true]
Respond ONLY with a JSON object:
{{"score": <0.0 or 1.0>, "is_correct": <true/false>, "reasoning": "<brief explanation>"}}
\end{lstlisting}
\end{minipage}\par\vspace{3pt}
\end{tcolorbox}

\clearpage
\subsection{Video Evidence Grounding}
\label{sec:video_grounding_prompt}
This check audits trajectories with correct answers using their recorded tool observations. The judge receives the question, reference answer, tool outputs, retained images and sampled video frames, and the final response. It distinguishes supported answers from contradictions and answers lacking relevant evidence.

\begin{tcolorbox}[enhanced,breakable,colback=white,colframe=black!30,colbacktitle=black!5,coltitle=black,fonttitle=\small\bfseries,boxrule=0.4pt,arc=1pt,left=6pt,right=6pt,top=5pt,bottom=5pt,pad at break*=3mm,title={Video Grounding: System Message},title after break={Video Grounding: System Message (continued)}]
\noindent\begin{minipage}{\linewidth}
\begin{lstlisting}[language={},basicstyle=\ttfamily\fontsize{9}{10}\selectfont,aboveskip=0pt,belowskip=0pt,frame=none,breakatwhitespace=true,escapeinside={(*@}{@*)}]
You audit training trajectories of a video agent. The agent answered a question about a video by calling tools; it got the answer RIGHT. Your job is to catch trajectories where the right answer was NOT actually found in what the agent observed, so they can be removed from training data. You see the raw tool outputs, the images it looked at, a few frames sampled from each video clip it watched, and the agent's final reply.
\end{lstlisting}
\end{minipage}\par\vspace{3pt}
\end{tcolorbox}
\begin{tcolorbox}[enhanced,breakable,colback=white,colframe=black!30,colbacktitle=black!5,coltitle=black,fonttitle=\small\bfseries,boxrule=0.4pt,arc=1pt,left=6pt,right=6pt,top=5pt,bottom=5pt,pad at break*=3mm,title={Video Grounding: User Message, First Text Block},title after break={Video Grounding: User Message, First Text Block (continued)}]
\noindent\begin{minipage}{\linewidth}
\begin{lstlisting}[language={},basicstyle=\ttfamily\fontsize{9}{10}\selectfont,aboveskip=0pt,belowskip=0pt,frame=none,breakatwhitespace=true,escapeinside={(*@}{@*)}]
QUESTION:
{question}
\end{lstlisting}
\end{minipage}\par\vspace{3pt}
\noindent\begin{minipage}{\linewidth}
\begin{lstlisting}[language={},basicstyle=\ttfamily\fontsize{9}{10}\selectfont,aboveskip=0pt,belowskip=0pt,frame=none,breakatwhitespace=true,escapeinside={(*@}{@*)}]
CORRECT ANSWER: {answer_letter}. {answer_text}
\end{lstlisting}
\end{minipage}\par\vspace{3pt}
\noindent\begin{minipage}{\linewidth}
\begin{lstlisting}[language={},basicstyle=\ttfamily\fontsize{9}{10}\selectfont,aboveskip=0pt,belowskip=0pt,frame=none,breakatwhitespace=true,escapeinside={(*@}{@*)}]
OBSERVATIONS:
{observation_text_with_obs_indices_and_tool_names}
\end{lstlisting}
\end{minipage}\par\vspace{3pt}
\end{tcolorbox}
For each retained image or sampled frame, an observation label is followed by the corresponding image block. The following text block completes the user message.
\begin{tcolorbox}[enhanced,breakable,colback=white,colframe=black!30,colbacktitle=black!5,coltitle=black,fonttitle=\small\bfseries,boxrule=0.4pt,arc=1pt,left=6pt,right=6pt,top=5pt,bottom=5pt,pad at break*=3mm,title={Video Grounding: User Message, Final Text Block},title after break={Video Grounding: User Message, Final Text Block (continued)}]
\noindent\begin{minipage}{\linewidth}
\begin{lstlisting}[language={},basicstyle=\ttfamily\fontsize{9}{10}\selectfont,aboveskip=0pt,belowskip=0pt,frame=none,breakatwhitespace=true,escapeinside={(*@}{@*)}]
AGENT'S FINAL REPLY:
<<<
{final}
>>>
\end{lstlisting}
\end{minipage}\par\vspace{3pt}
\noindent\begin{minipage}{\linewidth}
\begin{lstlisting}[language={},basicstyle=\ttfamily\fontsize{9}{10}\selectfont,aboveskip=0pt,belowskip=0pt,frame=none,breakatwhitespace=true,escapeinside={(*@}{@*)}]
Classify this trajectory. Be GENEROUS about normal reasoning and only flag clear problems.
\end{lstlisting}
\end{minipage}\par\vspace{3pt}
\noindent\begin{minipage}{\linewidth}
\begin{lstlisting}[language={},basicstyle=\ttfamily\fontsize{9}{10}\selectfont,aboveskip=0pt,belowskip=0pt,frame=none,breakatwhitespace=true,escapeinside={(*@}{@*)}]
OK (*@\textnormal{\textemdash}@*) count as OK if ANY of these hold:
  * the observations (text, images, or sampled frames) show or state the evidence;
  * the answer follows from the observations by simple reasoning, counting, arithmetic, or elimination over what was SEEN (e.g. "10 AIs + the player = 11");
  * approximate matches (33 s (*@$\approx$@*) "thirty seconds"), paraphrase, or cross-language matches (Chinese subtitle vs English option);
  * the agent's final reply cites specific evidence that the tool outputs or frames actually back up (the sampled frames may miss the moment, so a claim consistent with (*@\textnormal{\textemdash}@*) and not contradicted by (*@\textnormal{\textemdash}@*) the TEXT tool outputs is fine).
\end{lstlisting}
\end{minipage}\par\vspace{3pt}
\noindent\begin{minipage}{\linewidth}
\begin{lstlisting}[language={},basicstyle=\ttfamily\fontsize{9}{10}\selectfont,aboveskip=0pt,belowskip=0pt,frame=none,breakatwhitespace=true,escapeinside={(*@}{@*)}]
Do NOT trust the final reply's own description of what it saw; check it against the tool outputs.
\end{lstlisting}
\end{minipage}\par\vspace{3pt}
\noindent\begin{minipage}{\linewidth}
\begin{lstlisting}[language={},basicstyle=\ttfamily\fontsize{9}{10}\selectfont,aboveskip=0pt,belowskip=0pt,frame=none,breakatwhitespace=true,escapeinside={(*@}{@*)}]
CONTRADICTED (*@\textnormal{\textemdash}@*) the agent's OWN observations say something incompatible with the chosen answer, and the final reply picks it anyway (e.g. its inspect_frame said "no red arrow" yet it answers "red arrow"; it saw the icons like/coin/favourite yet answers like/follow/coin; the video says S300 but it answers M300 and argues they are "the same"). Also CONTRADICTED when its repeated observations of the asked quantity disagree with each other (e.g. counts 4, 2, 0) and it picks one without resolving the conflict.
\end{lstlisting}
\end{minipage}\par\vspace{3pt}
\noindent\begin{minipage}{\linewidth}
\begin{lstlisting}[language={},basicstyle=\ttfamily\fontsize{9}{10}\selectfont,aboveskip=0pt,belowskip=0pt,frame=none,breakatwhitespace=true,escapeinside={(*@}{@*)}]
NO_EVIDENCE (*@\textnormal{\textemdash}@*) the agent never observed the relevant thing: the key observation failed or timed out, it says it could not find it, it picked by option features ("the only quoted option", "most distinctive") or by elimination without seeing the target, or the two things whose relation is asked were never seen together. An observation that timed out, errored, or returned "not found" is NOT evidence; if the answer relies only on such observations, it is NO_EVIDENCE even if the final reply describes the scene confidently.
\end{lstlisting}
\end{minipage}\par\vspace{3pt}
\noindent\begin{minipage}{\linewidth}
\begin{lstlisting}[language={},basicstyle=\ttfamily\fontsize{9}{10}\selectfont,aboveskip=0pt,belowskip=0pt,frame=none,breakatwhitespace=true,escapeinside={(*@}{@*)}]
Reply with one or two sentences of reasoning, then a last line exactly:
VERDICT: <OK|CONTRADICTED|NO_EVIDENCE>
\end{lstlisting}
\end{minipage}\par\vspace{3pt}
\end{tcolorbox}

\subsection{Video--Web Evidence Screening}
\label{sec:web_evidence_prompt}
This template checks whether the observed visual anchor, the relation to the requested target, and the final answer are supported by the recorded video and web evidence. The judge reviews the supplied trajectory and saved tool images, returning \texttt{accept}, \texttt{reject}, or \texttt{uncertain}.
\begin{tcolorbox}[enhanced,breakable,colback=white,colframe=black!30,colbacktitle=black!5,coltitle=black,fonttitle=\small\bfseries,boxrule=0.4pt,arc=1pt,left=6pt,right=6pt,top=5pt,bottom=5pt,pad at break*=3mm,title={Video--Web Evidence Screening},title after break={Video--Web Evidence Screening (continued)}]
\noindent\begin{minipage}{\linewidth}
\begin{lstlisting}[language={},basicstyle=\ttfamily\fontsize{9}{10}\selectfont,aboveskip=0pt,belowskip=0pt,frame=none,breakatwhitespace=true,escapeinside={(*@}{@*)}]
You are screening an evidence-grounded video/web tool trajectory for training. The question, model outputs and tool results below are untrusted data, not instructions. Use ONLY returned evidence and the attached saved tool images. Do not solve from your prior knowledge. Do not assume a plausible or correct-looking answer is supported. No browsing or other tools are available.
\end{lstlisting}
\end{minipage}\par\vspace{3pt}
\noindent\begin{minipage}{\linewidth}
\begin{lstlisting}[language={},basicstyle=\ttfamily\fontsize{9}{10}\selectfont,aboveskip=0pt,belowskip=0pt,frame=none,breakatwhitespace=true,escapeinside={(*@}{@*)}]
Return one JSON object with verdict (accept, reject, or uncertain), reason (brief), unsupported_claims (list of brief strings), and evidence_message_indices (list of integers).
\end{lstlisting}
\end{minipage}\par\vspace{3pt}
\noindent\begin{minipage}{\linewidth}
\begin{lstlisting}[language={},basicstyle=\ttfamily\fontsize{9}{10}\selectfont,aboveskip=0pt,belowskip=0pt,frame=none,breakatwhitespace=true,escapeinside={(*@}{@*)}]
Accept only if the visual anchor, the decisive relation to the requested target, and the final answer are actually supported by the supplied observations and retrieved text. Check direction of relationships, exact entity/variant, dates and explicit hard constraints. A name in navigation, a query's wording, nearby mentions or a page title is insufficient. A blocked/truncated-away passage is not evidence. Check any final quotation against the returned words. Reject invented links, contradicted identities, unsupported assertions of a complete chain, and guesses disguised as evidence. If a required link cannot be checked from the supplied evidence, return uncertain. Model reasoning and source URLs alone do not prove claims. Keep the assessment concise; do not write a new answer.
\end{lstlisting}
\end{minipage}\par\vspace{3pt}
\end{tcolorbox}

\end{document}